\documentclass[11pt]{article}
\usepackage[margin=1in]{geometry}
\usepackage{amsmath,amssymb,booktabs,multirow,hyperref,xcolor,natbib,graphicx}
\usepackage[T1]{fontenc}
\usepackage{tikz,pgfplots}
\usepgfplotslibrary{groupplots}
\pgfplotsset{compat=1.18}
\usepackage{amsthm}
\newtheorem{proposition}{Proposition}

\definecolor{cblue}{HTML}{257DE0}
\definecolor{corange}{HTML}{F47230}
\definecolor{cgreen}{HTML}{00B894}

\title{What Is a Domain Theory Worth?\\Data Efficiency of Rule-Compiled Networks Trained by Abductive Local Credit}
\author{Diego Armando Resendez Prado$^{1}$\\[6pt]$^{1}$Independent Researcher, \texttt{diego.resendez@zero-oneit.com}}
\date{December 9, 2026}
\begin{document}
\maketitle

\begin{abstract}
Many problems come with expert rules but few labelled examples. We ask what such rules are worth to a neural network, measured in data, parameters and computation. Rules written as AND/OR/$m$-of-$n$ theories are compiled into a network. Each unit carries a learned certainty and a verdict that may be non-monotone. The network is trained by \emph{abductive local credit}: the repair logic of symbolic theory revision assigns targets to the network's rule units, example by example, and each unit learns toward its target with a local delta rule. During training no gradient is propagated through the network; the feedback weights are initialised once, with a single backward pass over at most 64 training examples. Training stops once the network's predictions on its training data no longer change.

We ran ten preregistered studies, and a preregistered re-analysis after review: on the classic expert theories (promoters, splice junctions), on tic-tac-toe, on the MONK problems, and on three UCI domain theories held out from the development of the method. We compared with models trained only on data, and with other ways of using the same rules. We separate two questions: what supplying the theory is worth, and what our way of training adds. \emph{The theory:} the rule-compiled network crossed the 80, 85 and 90\% accuracy thresholds first in significantly more splits in all 18 comparisons with models trained only on data, with 1.3 to 10 times fewer labelled examples (median 5). At 10 to 20 examples the theory itself contributes substantially: on three of five domains the theory alone was more accurate than every trained model. \emph{The training:} on splice with 20 examples, local credit was 7.3 points more accurate than tuned backpropagation on the same compiled network, and 12.7 points more accurate after corrupting antecedents at probability .3. Tuned backpropagation was more accurate on two low-data MONK conditions. At approximately the same number of parameters, the compiled network was 3 to 27 points more accurate than an MLP on four of five domains, and after training, configurations using 56 to 92\% fewer parameters met a one-point accuracy non-inferiority criterion (descriptive). The data and robustness results were obtained with a fixed training budget. With the final stopping rule, the examples needed were unchanged on two of three domains, and robustness to corrupted rules was not retested. All comparisons resample fixed benchmarks. With a test corrected for the overlap between splits, none of seven selected accuracy contrasts was significant, so they describe these benchmarks rather than new samples.

The advantage narrows as training sets grow. On tic-tac-toe with the incomplete theory, the data-only models overtake the compiled network at larger training sizes. Training is not cheaper per step than backpropagation. Stopping once the training predictions stabilise cuts computation up to tenfold and improves accuracy with exact theories, but it costs accuracy where a deep theory must be repaired from very few examples.

\end{abstract}

\section{Introduction}\label{sec:intro}
\begin{figure}[t]\centering
\begin{tikzpicture}
\begin{groupplot}[group style={group size=4 by 1, horizontal sep=0.75cm}, width=0.285\textwidth, height=4.2cm,
  xmode=log, xmin=8, ymin=50, ymax=100, tick label style={font=\scriptsize}, title style={font=\footnotesize},
  xlabel={training examples}, xlabel style={font=\scriptsize}, axis lines=left, ymajorgrids, grid style={gray!15},
  log ticks with fixed point, xtick={10,30,100,300,1000}]
\nextgroupplot[title={splice}, xmax=1100]
\addplot[cblue, thick, mark=*, mark size=1.2pt] coordinates {(10,82.7) (20,85.4) (30,86.9) (50,88.2) (75,89.6) (100,90.0) (150,91.1) (200,91.8) (300,92.6) (500,93.3) (1000,93.8)};
\addplot[corange, thick, mark=square*, mark size=1.2pt] coordinates {(10,55.3) (20,59.2) (30,61.3) (50,67.8) (75,74.7) (100,79.1) (150,83.9) (200,86.3) (300,89.1) (500,91.5) (1000,93.6)};
\addplot[gray, thick, dashed, mark=triangle*, mark size=1.2pt] coordinates {(10,51.2) (20,62.8) (30,71.1) (50,81.2) (75,86.6) (100,89.5) (150,91.6) (200,93.0) (300,93.9) (500,94.7) (1000,95.6)};
\addplot[black!40, thin] coordinates {(8,85) (1100,85)};
\addplot[black, densely dotted] coordinates {(8,62.6) (1100,62.6)};
\nextgroupplot[title={promoters}, xmax=80]
\addplot[cblue, thick, mark=*, mark size=1.2pt] coordinates {(10,90.7) (20,94.0) (30,95.1) (50,95.8) (75,96.9)};
\addplot[corange, thick, mark=square*, mark size=1.2pt] coordinates {(10,65.4) (20,75.4) (30,82.2) (50,87.8) (75,91.0)};
\addplot[gray, thick, dashed, mark=triangle*, mark size=1.2pt] coordinates {(10,63.4) (20,72.9) (30,80.3) (50,86.5) (75,90.3)};
\addplot[black!40, thin] coordinates {(8,85) (80,85)};
\addplot[black, densely dotted] coordinates {(8,80.6) (80,80.6)};
\nextgroupplot[title={Moral Reasoner}, xmax=110]
\addplot[cblue, thick, mark=*, mark size=1.2pt] coordinates {(10,93.5) (20,96.3) (30,96.8) (50,97.7) (75,98.7) (100,98.9)};
\addplot[corange, thick, mark=square*, mark size=1.2pt] coordinates {(10,67.3) (20,75.1) (30,78.9) (50,86.6) (75,89.6) (100,92.4)};
\addplot[gray, thick, dashed, mark=triangle*, mark size=1.2pt] coordinates {(10,69.0) (20,80.9) (30,88.9) (50,93.4) (75,94.7) (100,95.9)};
\addplot[black!40, thin] coordinates {(8,85) (110,85)};
\addplot[black, densely dotted] coordinates {(8,100) (110,100)};
\nextgroupplot[title={tic-tac-toe (incomplete)}, xmax=550]
\addplot[cblue, thick, mark=*, mark size=1.2pt] coordinates {(10,68.7) (20,77.3) (30,81.3) (50,85.7) (75,88.5) (100,90.2) (150,92.0) (200,93.0) (300,94.1) (500,94.5)};
\addplot[corange, thick, mark=square*, mark size=1.2pt] coordinates {(10,58.7) (20,62.4) (30,64.7) (50,71.2) (75,84.3) (100,93.9) (150,97.1) (200,97.8) (300,98.0) (500,98.2)};
\addplot[gray, thick, dashed, mark=triangle*, mark size=1.2pt] coordinates {(10,57.5) (20,62.1) (30,65.5) (50,68.2) (75,71.6) (100,75.2) (150,84.6) (200,91.4) (300,96.3) (500,98.7)};
\addplot[black!40, thin] coordinates {(8,85) (550,85)};
\addplot[black, densely dotted] coordinates {(8,82.5) (550,82.5)};
\end{groupplot}
\end{tikzpicture}
\caption{How fast each approach reaches a given accuracy (study S7, 40 new splits, mean test accuracy in \%). Blue: network compiled from the rules (untuned, fixed training budget). Orange: a tuned MLP. Grey, dashed: tuned gradient boosting. Thin line: the 85\% target. Dotted: the theory alone, applied symbolically (S11; 100\% on the Moral Reasoner). Promoters on a fixed test set (S11). With a useful theory, the compiled network starts near the target and reaches 80--90\% with up to 10$\times$ fewer examples. With an incomplete theory (tic-tac-toe) it is first to 80--85\%, but the standard models overtake it beyond 100 examples.}
\label{fig:curves}
\end{figure}
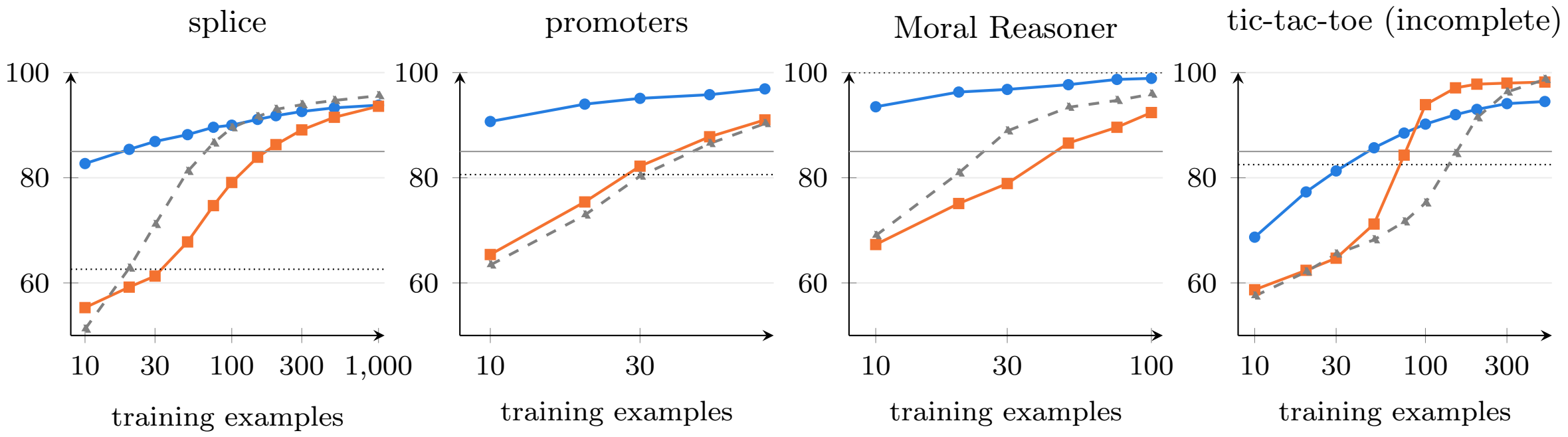

Many problems come with knowledge but little data. A biologist knows what a promoter or a splice site looks like, a credit officer knows the lending criteria, and a legal or medical code says when a case qualifies. Each labelled example, though, costs an experiment, an expert or a real case. A neural network trained only on data ignores that knowledge and must recover it from the examples. This paper measures what the knowledge is worth on the same problems: \emph{how many labelled examples, how many parameters and how much computation does each approach need to reach a given accuracy?} Fig.~\ref{fig:curves} gives the first part of the answer on four domains. A network compiled from the domain's rules starts near the target, and it reaches 80--90\% with up to 10 times fewer examples. Networks trained only on data catch up with a few hundred examples, and with the incomplete tic-tac-toe theory they overtake it.

Compiling rules into a network is not new. Knowledge-based artificial neural networks (KBANN)~\citep{towell1994kbann} turn a propositional domain theory into the topology and initial weights of a network, then refine it with backpropagation. In parallel, the theory-revision systems EITHER and NEITHER~\citep{ourston1994either,baffes1993neither} repair the theory symbolically. For every misclassified example they walk the AND/OR graph and decide which rule or antecedent is to blame. The two lines share benchmarks, such as promoters. Close precedents exist (RAPTURE gives per-example targets to newly created units, Sec.~\ref{sec:related}), but the symbolic repair was not used to assign targets to the existing hidden units of the compiled network.

We use it for exactly that. Backpropagation answers ``how much did this hidden unit contribute to the error?'' with the chain rule. A compiled theory can answer the same question with logic. If an AND that should have fired did not, its unsatisfied antecedents are to blame. If an OR that should have fired did not, the antecedent closest to firing should be repaired. These per-example targets let the rule units learn with a local delta rule, as Rosenblatt's perceptron does, but in every layer. No backward pass is made during training. One backward pass of the untrained network over at most 64 examples initialises the feedback weights. We hypothesise that the logic also explains where the method gains over backpropagation on the same network, which is with deep and wrong rules: a wrong rule receives its target from the logic of the rules above it, whereas backpropagation sends it a gradient computed through its own error.

\paragraph{An example.} Take the theory ``positive if ($A$ and $B$) or $C$'' and a positive example on which the network says no. The OR must fire. Its child $A\wedge B$ has $A$ satisfied and $B$ not, so it is one antecedent from firing, while $C$ is far from it. The OR therefore asks $A\wedge B$ to fire. An AND that must fire needs every antecedent, so the unit for $B$ receives the target ``satisfied'', and $C$ receives none. The unit for $B$ then moves its own weights toward firing on this example, using only its input and its target. Backpropagation would instead send a gradient to every unit, $C$ included. Fig.~\ref{fig:credit} draws two such cases.

\paragraph{Contributions.}
\begin{enumerate}
\item \textbf{What supplying a theory is worth.} We compare networks compiled from rules with networks trained only on data and with the theory applied symbolically, on the same problems. The measures are the examples and computation needed to reach fixed accuracies, the parameters needed at equal accuracy, and the size to which a trained network can be reduced (Sec.~\ref{sec:results}). At very few examples the theory itself accounts for much of the accuracy; our controls show this contribution but do not apportion the saving between theory and training.
\item \textbf{What abductive local credit adds.} NEITHER's per-example repair, used as the training signal of a continuous network whose units learn with local rules only (Sec.~\ref{sec:method}). Against backpropagation on the same compiled network, it gains on the deep splice theory and under corrupted rules, and not on the other domains.
\item \textbf{Formal properties:} what a unit computes, when a compiled theory is faithful, and why the targets are sound repairs (Sec.~\ref{sec:theory}).
\item \textbf{Ten preregistered studies and a preregistered re-analysis,} including three domain theories held out from the development of the method. Negative results and failed predictions are reported alongside the positive ones, and every claim is traced to its evidence (App.~\ref{app:record}).
\end{enumerate}

\paragraph{What we do not claim.} The method needs rules that can be written as AND/OR/$m$-of-$n$ conditions over observed attributes. It does not apply to raw images, audio or text, where no such rules exist. It does not beat models trained only on data once data are plentiful. And it does not make each training step cheaper than backpropagation.

\section{Related work}\label{sec:related}
\paragraph{Knowledge-based networks and theory revision.} KBANN~\citep{towell1994kbann,towell1990promoters} and its descendants TopGen and REGENT~\citep{opitz1993topgen,opitz1997regent} compile theories into networks and train them with backpropagation. RAPTURE~\citep{mahoney1993rapture} does the same for certainty-factor rule bases. It uses a modified backpropagation and adds rules with ID3. In its later version~\citep{mahoney1996rapture} it also adds hidden units with Upstart~\citep{frean1990upstart}, which gives per-example targets (false positives and false negatives) to \emph{newly created} units. EITHER and NEITHER~\citep{ourston1994either,baffes1993neither} repair a theory symbolically. In NEITHER~\citep{baffes1993neither}, at an AND node a generalising repair takes the union of the children's repairs, and at an OR node the smallest; specialisation reverses the choices. \textbf{Our target assignment adapts this logic}, and we do not claim the logic as new. What changes is its use: as a soft target for the existing hidden units of a continuous network with metaplastic local learning, not as an edit of the rule base. Explanation-based neural network learning (EBNN)~\citep{thrun1993ebnn} also extracts extra training information from each example with an approximate domain theory, but as slopes of a network that encodes the theory, not as targets for hidden units.

\paragraph{Neurosymbolic learning.} Abductive learning (ABL)~\citep{dai2019abl} uses logical abduction to revise the pseudo-labels of a perception model's outputs. It relies on an external solver, and the network is trained by backpropagation; ABL-Refl~\citep{ablrefl2024} adds a learned reflection vector. NeTheR~\citep{bocklandt2026nether} revises a probabilistic logic circuit. For each node it computes influence sets by intervention (setting the node to true or false), then uses them to pick greedy structural edits and to train newly inserted neural concepts by gradient. Semantic loss~\citep{xu2018semanticloss}, DeepProbLog~\citep{manhaeve2018deepproblog} and logical neural networks~\citep{riegel2020lnn} make logic differentiable. In our method, by contrast, the targets live on the hidden units of the network itself, and no gradient is propagated during training.

\paragraph{Learning without backpropagation.} Several lines replace backpropagation:
\begin{itemize}
\item target propagation~\citep{bengio2014tp,lee2015dtp,meulemans2020tp}, which computes layer targets with learned inverses;
\item FTPROP~\citep{friesen2018ftprop}, which in its mini-batch variant sets discrete targets for hard-threshold units from the sign of the derivative of the next layer's loss;
\item feedback alignment~\citep{lillicrap2016fa,nokland2016dfa}, which uses fixed random feedback;
\item three-factor rules~\citep{fremaux2016threefactor}, which multiply a local term by a broadcast modulator;
\item the Tsetlin machine~\citep{granmo2018tsetlin}, which gives local per-example feedback to flat clauses.
\end{itemize}
Our targets come from a compiled multi-level theory rather than from inverses, gradients or random projections. The one exception is a single backward pass that initialises the feedback weights before training.

\paragraph{Plasticity and complex neurons.} We use metaplasticity~\citep{abraham1996metaplasticity} as a per-synapse learning-rate state, and structural rewiring in the style of DEEP R, SET and RigL~\citep{bellec2018deepr,mocanu2018set,evci2020rigl}. Complex-valued neurons have a long history~\citep{aizenberg2011mvn}. Recent oscillator-based agents combine phase with local plasticity~\citep{phasoragents2026}, but do not use compiled rules.

\section{The method}\label{sec:method}
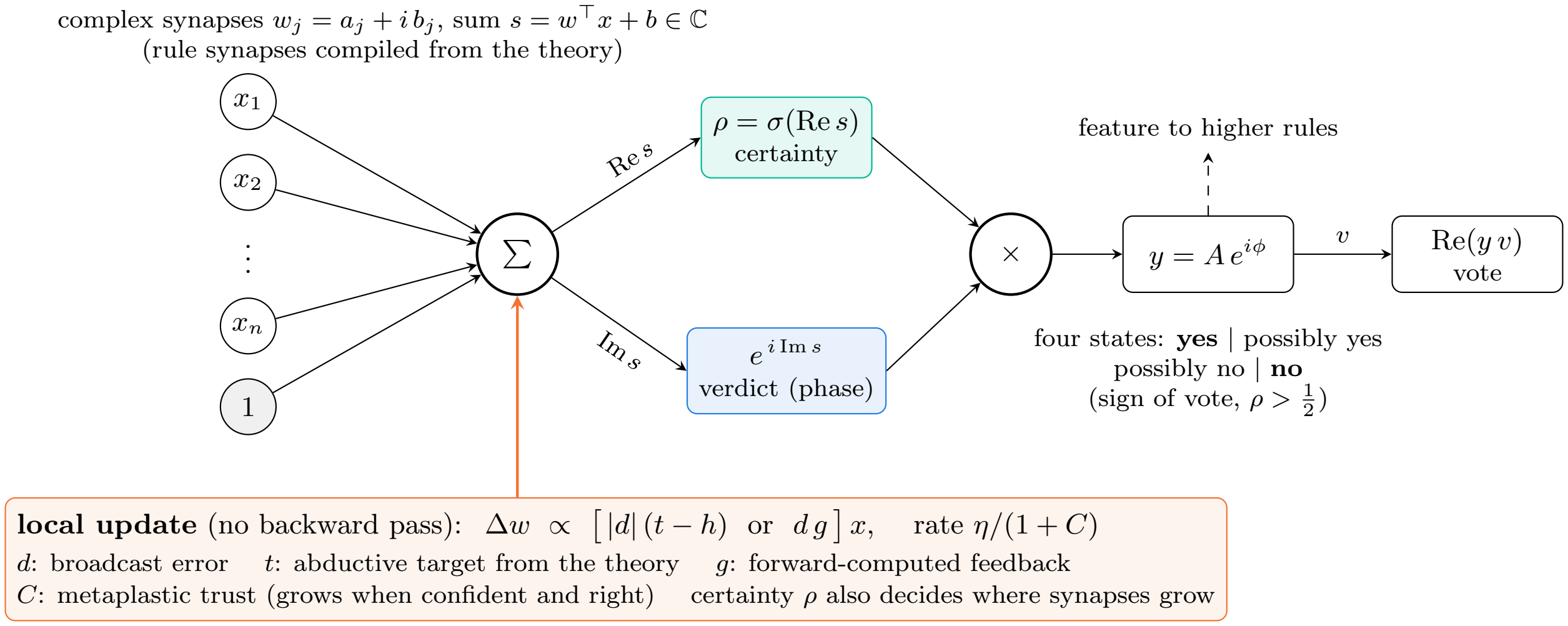
\begin{figure}[t]\centering
\begin{tikzpicture}[>=stealth, font=\footnotesize, scale=0.95, transform shape,
  inp/.style={circle, draw, minimum size=0.62cm, inner sep=0pt, fill=white},
  op/.style={circle, draw, thick, minimum size=0.9cm, inner sep=0pt, fill=white},
  blk/.style={draw, rounded corners=3pt, minimum height=0.85cm, minimum width=1.9cm, align=center, fill=white},
  lab/.style={font=\scriptsize}]
  \node[inp] (x1) at (0, 2.6) {$x_1$};
  \node[inp] (x2) at (0, 1.7) {$x_2$};
  \node      (xd) at (0, 0.95) {$\vdots$};
  \node[inp] (xn) at (0, 0.1) {$x_n$};
  \node[inp, fill=gray!12] (one) at (0,-0.8) {$1$};
  \node[op] (sum) at (3, 0.9) {$\sum$};
  \foreach \i in {x1,x2,xn,one} \draw[->] (\i) -- (sum);
  \node[lab, align=center] at (1.5, 3.35) {complex synapses $w_j=a_j+i\,b_j$, sum $s=w^{\top}x+b\in\mathbb{C}$\\(rule synapses compiled from the theory)};
  \node[blk, fill=cgreen!10, draw=cgreen] (re) at (6, 2.2) {$\rho=\sigma(\operatorname{Re}s)$\\[-1pt]\scriptsize certainty};
  \node[blk, fill=cblue!10, draw=cblue] (im) at (6,-0.4) {$e^{\,i\operatorname{Im}s}$\\[-1pt]\scriptsize verdict (phase)};
  \draw[->] (sum) -- node[pos=0.6, above, sloped, lab] {$\operatorname{Re}s$} (re.west);
  \draw[->] (sum) -- node[pos=0.6, below, sloped, lab] {$\operatorname{Im}s$} (im.west);
  \node[op] (mul) at (8.5, 0.9) {$\times$};
  \draw[->] (re.east) -- (mul);
  \draw[->] (im.east) -- (mul);
  \node[blk] (y) at (10.7, 0.9) {$y=A\,e^{i\phi}$};
  \draw[->] (mul) -- (y);
  \node[blk] (vote) at (13.7, 0.9) {$\operatorname{Re}(y\,v)$\\[-1pt]\scriptsize vote};
  \draw[->] (y) -- node[above, lab] {$v$} (vote);
  \draw[->, dashed] (y.north) -- ++(0,0.7) node[above, lab] {feature to higher rules};
  \node[lab, align=center, anchor=north] at ([yshift=-0.25cm]y.south) {four states: \textbf{yes} $|$ possibly yes\\possibly no $|$ \textbf{no}\\(sign of vote, $\rho>\frac12$)};
  \node[blk, draw=corange, fill=corange!8, minimum width=8.3cm, align=left] (learn) at (4.1,-2.5)
     {\textbf{local update} (no backward pass): $\ \Delta w\ \propto\ \big[\,|d|\,(t-h)\ \text{ or }\ d\,g\,\big]\,x$, \quad rate $\eta/(1+C)$\\[1pt]
      \scriptsize $d$: broadcast error \quad $t$: abductive target from the theory \quad $g$: forward-computed feedback\\[-1pt]
      \scriptsize $C$: metaplastic trust (grows when confident and right) \quad certainty $\rho$ also decides where synapses grow};
  \draw[->, corange, thick] (learn.north -| sum) -- (sum.south);
\end{tikzpicture}
\caption{The complex graded perceptron. As in a perceptron, inputs are weighted and summed, but the synapses and bias are complex: $s=w^\top x+b$. The real part, passed through a sigmoid, is the unit's \emph{certainty} $\rho$, and the imaginary part sets the \emph{verdict} angle through Euler's formula $e^{i\operatorname{Im}s}$. Their product gives the output $y=A\,e^{i\phi}$, with $A=\rho$ for rule units; pattern and free units vote with a fixed amplitude $A=\tfrac12$ and train $\rho$ toward a separate local target. The output is projected by the output synapse $v$ into a vote and passed upward as a feature to higher rules. Sign of vote $\times$ certainty gives the four states. Learning is local. Each synapse moves toward the unit's own abductive target $t$, or along a forward-computed feedback $g$, at a rate slowed by its metaplastic trust $C$. Fig.~\ref{fig:neuron} shows the same unit in the complex plane.}
\label{fig:perceptron}
\end{figure}
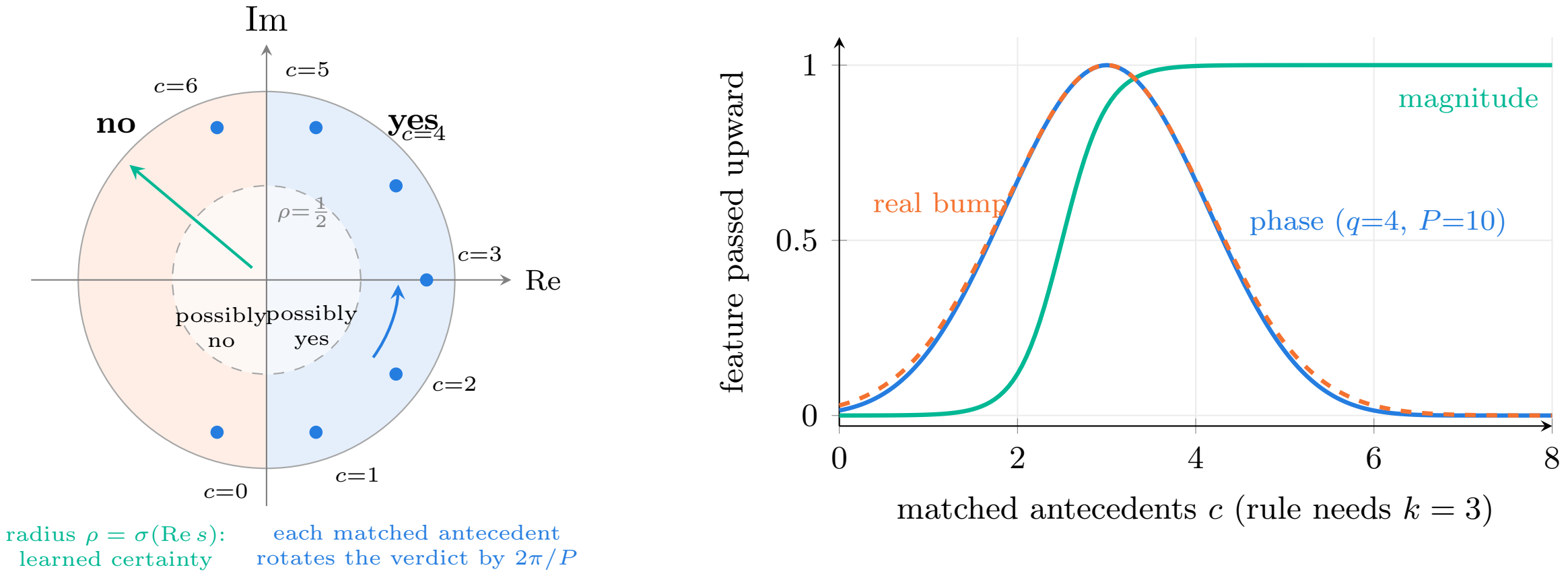
\begin{figure}[t]\centering
\begin{minipage}{0.47\textwidth}\centering
\begin{tikzpicture}[scale=1.85, >=stealth]
  \fill[cblue!12] (0,-1) arc (-90:90:1) -- (0,0.5) arc (90:-90:0.5) -- cycle;
  \fill[cblue!5] (0,-0.5) arc (-90:90:0.5) -- cycle;
  \fill[corange!5] (0,0.5) arc (90:270:0.5) -- cycle;
  \fill[corange!12] (0,1) arc (90:270:1) -- (0,-0.5) arc (270:90:0.5) -- cycle;
  \draw[gray!70] (0,0) circle (1);
  \draw[gray!70, dashed] (0,0) circle (0.5);
  \draw[->, gray] (-1.25,0) -- (1.3,0) node[right, black, font=\scriptsize] {Re};
  \draw[->, gray] (0,-1.2) -- (0,1.25) node[above, black] {\small $\operatorname{Im}$};
  \node[font=\footnotesize] at (0.78,0.82) {\textbf{yes}};
  \node[font=\tiny, align=center] at (0.24,-0.25) {possibly\\yes};
  \node[font=\tiny, align=center] at (-0.24,-0.25) {possibly\\no};
  \node[font=\footnotesize] at (-0.8,0.82) {\textbf{no}};
  \node[font=\tiny, gray] at (0.2,0.36) {$\rho{=}\frac12$};
  \foreach \c in {0,...,6} {
    \pgfmathsetmacro{\ang}{360*(\c-3)/10}
    \fill[cblue] (\ang:0.85) circle (0.035);
    \node[font=\tiny] at (\ang+7:1.14) {$c{=}\c$};
  }
  \draw[->, cblue, thick] (-36:0.7) arc (-36:-2:0.7);
  \node[font=\tiny, cblue, align=center] at (0.8,-1.42) {each matched antecedent\\rotates the verdict by $2\pi/P$};
  \draw[->, cgreen, thick] (140:0.1) -- (140:0.95);
  \node[font=\tiny, cgreen, align=center] at (-0.8,-1.42) {radius $\rho=\sigma(\operatorname{Re}s)$:\\learned certainty};
\end{tikzpicture}
\end{minipage}\hfill
\begin{minipage}{0.52\textwidth}\centering
\begin{tikzpicture}
\begin{axis}[width=\textwidth, height=5.4cm, xlabel={matched antecedents $c$ (rule needs $k=3$)},
  ylabel={feature passed upward}, xmin=0, xmax=8, ymin=-0.03, ymax=1.08, axis lines=left,
  grid=major, grid style={gray!15}, tick label style={font=\footnotesize}, label style={font=\footnotesize},
  samples=161, domain=0:8, clip=false]
  \addplot[cgreen, line width=1.2pt] {1/(1+exp(-4*(x-2.5)))};
  \node[cgreen, font=\scriptsize, anchor=east] at (axis cs:8,0.9) {magnitude};
  \addplot[cblue, line width=1.2pt] {((1+cos(deg(2*pi*(x-3)/10)))/2)^4};
  \node[cblue, font=\scriptsize, anchor=west] at (axis cs:4.45,0.55) {phase ($q{=}4$, $P{=}10$)};
  \addplot[corange, line width=1.2pt, dashed] {exp(-(2*pi*(x-3)/10)^2)};
  \node[corange, font=\scriptsize, anchor=east] at (axis cs:2.05,0.6) {real bump};
\end{axis}
\end{tikzpicture}
\end{minipage}
\caption{The complex graded neuron. \textbf{Left:} the output $y=A\,e^{i\phi}$ in the complex plane ($A=\rho$ for rule units, $A=\tfrac12$ for pattern and free units), rotated by the phase of the unit's output synapse $v$. The vote is the sign of the real part (right half-plane = \emph{yes}). For a rule unit the radius is the certainty $\rho$; the dashed circle $\rho=\tfrac12$ separates sure from \emph{possibly}. A compiled phase rule turns additive evidence into rotation: with $W=i2\pi w/P$ and $b=-i2\pi k/P$, the verdict angle is $\phi=2\pi(c-k)/P$. Exactly $k$ matches point the verdict to \emph{yes}, near matches land close to it, and far ones point away. \textbf{Right:} the feature each kind of unit passes upward as a function of the number of matched antecedents. The magnitude channel is a monotone KBANN threshold. The phase channel is a near-match window that peaks at $c=k$ (Prop.~\ref{prop:window}). The preregistered control (dashed) uses a real non-periodic bump with the same local width and performs the same (Sec.~\ref{sec:confirm}).}
\label{fig:neuron}
\end{figure}
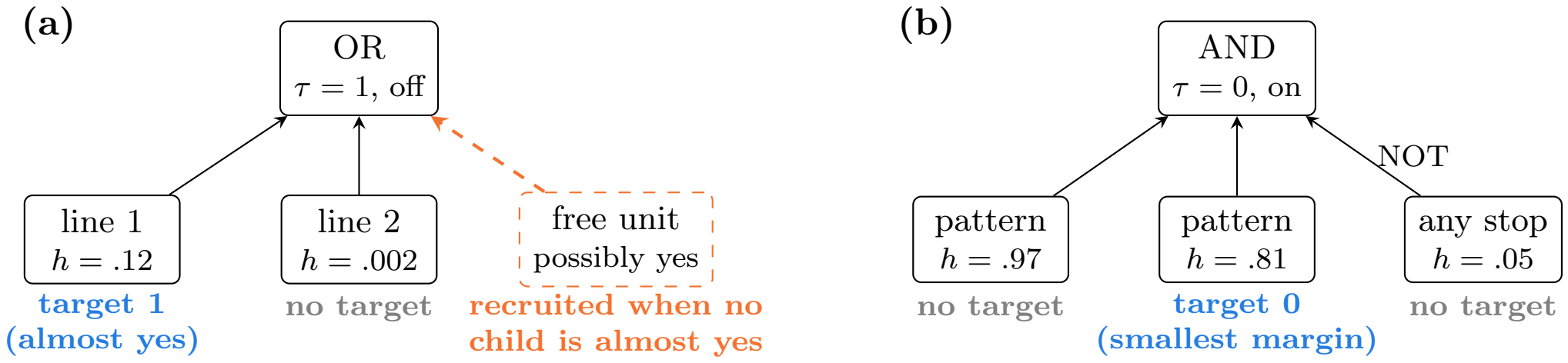
\begin{figure}[t]\centering
\begin{tikzpicture}[scale=0.92, transform shape, font=\footnotesize, >=stealth,
  gate/.style={draw, rounded corners=2pt, minimum width=1.3cm, minimum height=0.62cm, align=center, fill=white},
  leaf/.style={draw, rounded corners=2pt, minimum width=1.45cm, minimum height=0.62cm, align=center, fill=white},
  tgt/.style={font=\scriptsize\bfseries}]
  \node[gate] (or) at (0,2.2) {OR\\[-1pt]\scriptsize $\tau=1$, off};
  \node[leaf] (a) at (-2.4,0.6) {line 1\\[-1pt]\scriptsize $h=.12$};
  \node[leaf] (b) at (0,0.6) {line 2\\[-1pt]\scriptsize $h=.002$};
  \node[leaf, dashed, draw=corange] (u) at (2.4,0.6) {free unit\\[-1pt]\scriptsize possibly yes};
  \draw[->] (a) -- (or); \draw[->] (b) -- (or); \draw[->, dashed, corange, thick] (u) -- (or);
  \node[tgt, cblue, align=center] at (-2.4,-0.2) {target 1\\(almost yes)};
  \node[tgt, gray] at (0,-0.05) {no target};
  \node[tgt, corange, align=center] at (2.4,-0.2) {recruited when no\\child is almost yes};
  \node[font=\small\bfseries] at (-2.9,2.6) {(a)};
  \begin{scope}[xshift=8.2cm]
  \node[gate] (and) at (0,2.2) {AND\\[-1pt]\scriptsize $\tau=0$, on};
  \node[leaf] (p) at (-2.3,0.6) {pattern\\[-1pt]\scriptsize $h=.97$};
  \node[leaf] (q) at (0,0.6) {pattern\\[-1pt]\scriptsize $h=.81$};
  \node[leaf] (s) at (2.3,0.6) {any stop\\[-1pt]\scriptsize $h=.05$};
  \draw[->] (p) -- (and); \draw[->] (q) -- (and); \draw[->] (s) -- node[right, font=\scriptsize] {NOT} (and);
  \node[tgt, gray] at (-2.3,-0.05) {no target};
  \node[tgt, cblue, align=center] at (0,-0.2) {target 0\\(smallest margin)};
  \node[tgt, gray] at (2.3,-0.05) {no target};
  \node[font=\small\bfseries] at (-2.9,2.6) {(b)};
  \end{scope}
\end{tikzpicture}
\caption{Abductive local credit on one example. Targets flow down the compiled AND/OR graph using NEITHER's repair logic and only forward values $h$. Each unit then updates its own synapses with a local delta rule weighted by the network's error $|d|$. \textbf{(a)} An OR that should fire but did not. The child closest to firing, missing one antecedent (\emph{almost yes}), gets target 1, and a child far from firing gets none. If no child is almost yes, the theory may lack a rule. As a heuristic, the unit that is most \emph{possibly yes} on such failures is recruited as a new child (induction, Sec.~\ref{sec:induction}). \textbf{(b)} An AND that fired wrongly. Only the child with the smallest margin is pushed to fail. An AND that should fire pushes every child to be satisfied, and an OR that should not fire pushes every child off.}
\label{fig:credit}
\end{figure}
\subsection{Compiling a theory into a network}\label{sec:units}
A \emph{domain theory} is a set of propositional rules, each an AND, OR or $m$-of-$n$ condition over input attributes or over other rules, possibly with negated antecedents. The rule dependencies are acyclic. Each rule becomes one unit, and a unit sits one layer above the highest rule it reads. Each layer reads the input together with the outputs of all lower layers. Every unit also has a synapse to the output. For a binary network, the output is $p=\sigma\big(\sum_\ell\operatorname{Re}(Y_\ell v_\ell)+c\big)$, where $Y_\ell$ holds the outputs of layer $\ell$ and $v_\ell$ their output synapses. The logit bias $c$ is the sum of the layer readout biases. The output synapses of the top rules start at their compiled weights; other rule readouts start at zero and are learned. For splice, two binary networks score the two splice classes, and the predicted class is the largest of those scores and a constant $0.5$ for the non-splice class. Table~\ref{tab:notation} collects the notation. A few randomly connected \emph{free} units per layer give the network room to learn what the theory lacks.

A unit has two real channels. We write them compactly as one complex weight: for an input $x$, $s=Wx+b$ with $W,b$ complex and inactive weights masked to zero, and
\begin{equation}
\rho=\sigma(\operatorname{Re}s),\qquad \phi=\operatorname{Im}s,\qquad y=A\,e^{i\phi},
\end{equation}
where $\sigma(u)=(1+e^{-u})^{-1}$. The first channel, $\rho$, is the unit's \emph{certainty}. The second, $\phi$, is its \emph{verdict}. Two kinds of unit use them differently.
\begin{itemize}
\item \textbf{Rule units} (AND, OR, $m$-of-$n$) are KBANN threshold units: ``at least $k$ of the antecedents $w$'' becomes $W=\omega w$ and $b=-\omega(k-\tfrac12)$, with $\omega=4$ for positive antecedents. With signed weights $w_i\in\{-1,0,1\}$ and $k_-$ negated literals, the signed count is $w^\top x$ and the bias is $-\omega(k-k_--\tfrac12)$. Their output is $A=\rho$ and they pass up $f=\operatorname{Re}y$. In practice they use only the real channel (Sec.~\ref{sec:whycomplex}).
\item \textbf{Pattern units} express a \emph{near match}, ``about $k$ of these antecedents''. Such a window cannot be expressed by a single threshold. Each matched antecedent rotates the verdict by $2\pi/P$: $W=i\,2\pi w/P$, $b=\beta-i\,2\pi k/P$, with $P=2k+4$. The unit passes up $f=2A\big(\tfrac{1+\cos\phi}{2}\big)^q$, with $A=\tfrac12$ and sharpness $q$. Free units are of this kind.
\end{itemize}
Crossing verdict and certainty gives four graded states: \emph{yes}, \emph{possibly yes}, \emph{possibly no} and \emph{no}. For pattern and free units the certainty is trained toward a local target, ``did my vote push in the right direction on this example?''. Rule synapses start with a prior trust proportional to the untrained theory's skill on the training set.

\begin{table}[t]\centering\small
\caption{Notation.}\label{tab:notation}
\begin{tabular}{lp{0.6\textwidth}}\toprule
$x$ & input of a layer: the attributes and the features of all lower layers\\
$W,b$; $s=Wx+b$ & complex weights and bias of a unit; its pre-activation\\
$\rho=\sigma(\operatorname{Re}s)$, $\phi=\operatorname{Im}s$ & certainty and verdict\\
$y=A\,e^{i\phi}$ & unit output ($A=\rho$ for rule units, $A=\tfrac12$ for pattern and free units)\\
$f$ & feature passed upward: $\operatorname{Re}y$ (rule units) or the window $2A\big(\tfrac{1+\cos\phi}{2}\big)^q$ (pattern units)\\
$h$ & feature read by the rule logic: $\rho$ (rule units) or $\big(\tfrac{1+\cos\phi}{2}\big)^q$; satisfied when $h>\tfrac12$\\
$v$; $p$ & output synapse of a unit; network output\\
$y^\ast\in\{0,1\}$; $d=y^\ast-p$ & label; network error\\
$t$; $m_c$ & local target of a unit; margin of a child $c$\\
$C_{ij}$; $B_j$, $g_j$ & trust of a synapse; feedback weight and gated feedback of a unit\\\bottomrule
\end{tabular}\end{table}
\subsection{Abductive local credit}\label{sec:credit}
Every learning signal combines the network's error $d=y^\ast-p$, where $y^\ast$ is the label, with quantities from the forward pass. During training no gradient is propagated through the network. The only backward pass is the one that initialises the feedback weights below.

\paragraph{Rule targets.} Each rule with a nonzero current output weight seeds a target with the label for a positive readout and its complement otherwise. In the repair traversal, a rule with lower-layer rule children is treated as an AND if its compiled threshold parameter is at least the number of positive rule children, and as an OR otherwise. Going down the rule graph, a node $a$ with target $\tau_a$ hands each child $c$ (of sign $s_c$, $+1$ for a positive child and $-1$ for a negated child) a target, using the child's margin $m_c=s_c(h_c-\tfrac12)$:
\begin{itemize}
\item \textbf{AND, $\tau=1$:} every child must be satisfied.
\item \textbf{AND, $\tau=0$:} the child with the smallest margin must be unsatisfied.
\item \textbf{OR, $\tau=0$:} every child must be unsatisfied.
\item \textbf{OR, $\tau=1$:} the child with the largest margin must be satisfied, provided it is \emph{almost yes} ($m_c>-\delta$, with $\delta=\tfrac12-\sigma(-2.5)$).
\end{itemize}
These choices follow NEITHER's minimal repairs~\citep{baffes1993neither}. Choosing the child by its margin is a heuristic inspired by NEITHER, which chooses repairs by searching the theory. Two cases fall outside the rules above. When an OR must fire and no child is almost yes, no child receives a target, and the example is left to induction (Sec.~\ref{sec:induction}). When two parents share a child, the later parent overwrites the earlier assignment, including when it assigns no target. Targets are applied to the rule units whose output synapse is zero at initialisation, and to recruited units (Sec.~\ref{sec:induction}). Each such unit steps toward its target $t$, weighted by the size of the network's error:
\begin{equation}
\Delta\operatorname{Re}s\propto|d|\,(t-\rho)\ \text{(rule units)},\qquad \Delta\operatorname{Im}s\propto|d|\,(t-h)\,\partial h/\partial\phi\ \text{(pattern units)}.
\end{equation}
Units whose output synapse is nonzero at initialisation receive the direct signal $d\,v$ with the layer normalisation below. For a rule unit whose only path to the output is that synapse, the resulting update uses the gradient up to positive scaling (Prop.~\ref{prop:wirtinger}). Pattern and free units vote with a constant amplitude and train their certainty toward a different target, so for them only the verdict part follows the gradient.

\paragraph{Gated feedback.} The rule units whose output synapse is zero at initialisation also receive a feedback signal. For each, a feedback weight $B_j$ is computed once, before training. It is the mean derivative of the untrained network's logit with respect to the unit's feature, obtained by one backward pass over at most 64 training examples. It is then re-weighted per example by how open the unit's ancestors are: $g_j(x)=B_j\,G_j(x)/(\overline{G_j}+10^{-12})$, where the bar denotes the training-batch mean. In top-down order, each parent contributes its gate times the absolute local slope of its feature to each child. A parent outside the fixed feedback mask contributes its slope alone. The traversal uses the current repair graph, including recruited edges, and forward values. Outside the mask the direct signal uses $v_j/\max(1,\operatorname{mean}_{i\,\mathrm{active}}|v_i|)$.

\subsection{Growing missing rules}\label{sec:induction}
Suppose an OR must fire and no child is almost yes. The algorithm treats this as a possible missing rule. Such examples are recorded as failures. Every 100 steps, for each such OR with at least two failures, the algorithm considers live units in the deepest existing child layer that are not already its children. It recruits the unit with the largest difference between mean feature on failures and mean feature on examples where the parent should stay off, up to three recruits per rule. The recruit then receives targets like any other child.

\subsection{Plasticity and stopping}\label{sec:plasticity}
\begin{itemize}
\item \textbf{Metaplasticity.} Each synapse learns at rate $\eta/(1+C_{ij})$. Its trust $C_{ij}$ grows when the unit is confident and right, and shrinks when it is wrong, so synapses that keep confirming their rule become stable.
\item \textbf{Structural plasticity.} Every 100 steps rewiring swaps a decaying fraction of eligible synapses, ranking removals by weight magnitude times one plus trust and additions by eligibility magnitude weighted toward uncertain units. Recruitment can add synapses separately.
\item \textbf{Stopping.} Training ends once no prediction on the training set has changed for 200 steps, or after 2000 steps. No examples are set aside for validation, because they are scarce.
\end{itemize}
The numerical hyperparameters (learning rate $0.5$, step budget, trust rate, number of free units) were fixed on a pilot task (App.~\ref{app:life}) and were not tuned on the evaluation domains. Several design choices were made on development splits of promoters, splice and tic-tac-toe (App.~\ref{app:dev}): the sharpness $q$, the almost-yes threshold $\delta$, the initialisation of recruited units and the restriction of induction to ORs. The stopping rule was fixed on development splits before its own study (S8).

\begin{figure}[t]\centering\small
\fbox{\begin{minipage}{0.95\textwidth}
\textbf{Training one network} (every step uses all $n$ training examples)
\begin{enumerate}
\item Compile the theory into layers (Sec.~\ref{sec:units}). Set the output synapses of the top rules to their compiled weights and the others to zero.
\item Once: run the untrained network backward over at most 64 training examples, and set $B_j$ to the mean derivative of the logit with respect to $f_j$ for each rule unit whose output weight is initially zero.
\item Repeat for at most 2000 steps:
\begin{enumerate}
\item Forward pass: $\rho,\phi,h,f$ for every unit, the output $p$ and the error $d=y^\ast-p$.
\item Top-down over the rule graph: seed targets at rules with nonzero readouts using the label and the readout sign, assign child targets by the four rules of Sec.~\ref{sec:credit}, record each OR that found no almost-yes child, and accumulate the gates $G_j$.
\item Form each unit's signal by applying direct or gated feedback according to the feedback mask and adding the target term of Sec.~\ref{sec:credit} wherever a unit is eligible and has a target. Pattern and free units also train their certainty toward ``my vote pushed the right way''.
\item Update every synapse at rate $\eta/(1+C_{ij})$, then the output synapses and the trusts $C_{ij}$.
\item Every 100 steps: recruit children for the ORs with recorded failures, and rewire the weakest synapses.
\item Stop once no training prediction has changed for 200 steps.
\end{enumerate}
\end{enumerate}
\end{minipage}}
\caption{The training procedure of the final method (v1.1.0). v1.0.0 omits the stopping test in the last step.}\label{fig:algo}
\end{figure}

\subsection{Formal properties}\label{sec:theory}
Fig.~\ref{fig:algo} summarises the procedure. 
Below, a compiled unit's \emph{matched count} is $c=w^\top x$, and a feature is \emph{satisfied} when $h>\tfrac12$.

\begin{proposition}[Complex weights give two separately parameterised channels]\label{prop:wirtinger}
Write $s=a+i\phi$ and $y=\sigma(a)e^{i\phi}$, and let the unit contribute $z_j=\operatorname{Re}(y\,v)$ to the logit. Then
\[
\frac{\partial z_j}{\partial a}=\rho(1-\rho)\operatorname{Re}(e^{i\phi}v),\qquad
\frac{\partial z_j}{\partial\phi}=-\rho\operatorname{Im}(e^{i\phi}v).
\]
For real inputs $x$ held fixed, the direct readout contribution to the log-likelihood gradient with respect to $W$ is
$\nabla_{W}\,\ell=d\,\big(\partial z_j/\partial a+i\,\partial z_j/\partial\phi\big)\,x^\top$ (the real-coordinate gradient packed as a complex number, equivalently $2\partial\ell/\partial\overline W$ for this contribution). Here $d=y^\ast-p$ is the broadcast error.
\end{proposition}
\begin{proof}
For $v\ne0$, the polar form $y\,v=\sigma(a)\,|v|\,e^{i(\phi+\arg v)}$ gives $z_j=\sigma(a)|v|\cos(\phi+\arg v)$. Differentiating gives both expressions. For $v=0$, both derivatives vanish. The real part of $W$ enters only $a$ and the imaginary part only $\phi$, each with coefficient $x$. Finally, $\partial\ell/\partial z=d$ for the logistic log-likelihood.
\end{proof}
The real and imaginary parts of $W$ are thus separate parameters, each with its own real gradient, although each gradient depends on both channels through $\rho$ and $\phi$. We use the first for certainty and the second for the verdict. For a rule unit, whose amplitude is $A=\rho$ as in the derivation and whose only path to the output is its own synapse $v$, the direct signal of Sec.~\ref{sec:credit} is this exact gradient up to a positive per-layer scale and the per-synapse rate of metaplasticity. For a pattern or free unit of constant amplitude $A$, the direct derivative with respect to $a$ is zero, and the derivative with respect to $\phi$ uses $A$ in place of $\rho$. Euler's identity $e^{i(b_1+b_2)}=e^{ib_1}e^{ib_2}$ turns additive evidence into a rotation of the verdict, and Prop.~\ref{prop:window} uses this.

\begin{proposition}[One phase unit computes a near-match window]\label{prop:window}
Let $W=i\,2\pi w/P$ and $b=\beta-i\,2\pi k/P$. Then $\phi=2\pi(c-k)/P$ and the feature is
$h(c)=\big(\tfrac{1+\cos\phi}{2}\big)^q=|\cos\!\big(\pi(c-k)/P\big)|^{2q}$. For $0\le k\le n$ and $q>0$, the function $h$ equals 1 iff $c\equiv k \pmod P$, and it decreases strictly in $|c-k|$ on $|c-k|\le P/2$. With $P=2k+4$ and $c\in[0,n]$, two things follow. There is no false full match ($h=1$ only at $c=k$) whenever the fan-in satisfies $n<3k+4$. And $h$ is unimodal in $c$ (a window peaked at $k$) whenever $n\le 2k+2$. In contrast, any single real unit $g(\alpha c+\gamma)$ with monotone $g$ is monotone in $c$, so it cannot compute a window with an interior peak ($0<k<n$); a real unit with a non-monotone activation can. For exact-match patterns ($k=n$, as in promoters) the peak is at the boundary, both conditions hold trivially, and a single threshold would also recognise the full match on integer counts.
\end{proposition}
\begin{proof}
Substituting gives $\phi$. The half-angle identity gives $h=|\cos(\phi/2)|^{2q}$, which is maximal at $\phi\in2\pi\mathbb{Z}$ and strictly decreasing in $|\phi|$ on $[0,\pi]$. The next $c$ with $\phi\in2\pi\mathbb{Z}$ after $k$ is $k+P=3k+4$, and the one before it is negative. Finally, $|c-k|\le P/2=k+2$ holds for all $c\in[0,n]$ iff $n\le2k+2$. The last claim holds because a composition of monotone maps is monotone.
\end{proof}
\noindent Because the promoters patterns are exact matches, Prop.~\ref{prop:window} does not explain the gain of the phase unit there; that gain is an empirical finding (Sec.~\ref{sec:components}).

\begin{proposition}[A worst-case guarantee for soft compilation]\label{prop:faithful}
Consider a magnitude unit compiled with gain $\omega>0$ over child features $f\in[0,1]$, with activation read at $h>\tfrac12$. Use the literal feature $u=f$ for a positive child and $u=1-f$ for a negated child, with the bias adjusted as in Sec.~\ref{sec:units}. Suppose $0\le\varepsilon<\tfrac12$, with $u\ge1-\varepsilon$ for satisfied literals and $u\le\varepsilon$ for unsatisfied ones.
\begin{itemize}
\item An AND of $k$ children (literal-coordinate offset $-\omega(k-\frac12)$) is guaranteed to fire when all children are satisfied iff $\varepsilon<1/(2k)$.
\item An OR of $n$ children (literal-coordinate offset $-\omega/2$) is guaranteed to stay off when all children are unsatisfied iff $\varepsilon\le1/(2n)$. The equality is allowed because $h=\tfrac12$ counts as off.
\end{itemize}
With these same bounds, an AND stays off if at least one literal is unsatisfied, and an OR fires if at least one is satisfied. A compiled threshold child with matched count exactly at its required count has $f=\sigma(\omega/2)$, and one count below has $f=\sigma(-\omega/2)$; with $\omega=4$ this gives $\varepsilon\approx0.119$. Under that assumption about its children, the guarantee covers AND and OR fan-in up to 4.
\end{proposition}
\begin{proof}
The bounds are attained by taking all literal features at the corresponding endpoints. For the AND, $s\ge\omega(k(1-\varepsilon)-k+\tfrac12)=\omega(\tfrac12-k\varepsilon)$, which is $>0$ for every admissible state iff $\varepsilon<1/(2k)$. For the OR, $s\le\omega(n\varepsilon-\tfrac12)$, which is $\le0$ for every admissible state iff $\varepsilon\le1/(2n)$. With an unsatisfied literal the AND sum is at most $k-1+\varepsilon<k-\tfrac12$. With a satisfied literal the OR sum is at least $1-\varepsilon>\tfrac12$. The two threshold-child outputs give the common error bound $\varepsilon=\sigma(-\omega/2)$.
\end{proof}
This is a worst-case bound, not a requirement. A unit with a larger fan-in can still be faithful on the states the data actually reach, and in a deep graph the bound must be propagated layer by layer, or the relevant states checked directly. It quantifies the known softness of KBANN compilation, and it predicts an observation. The exact tic-tac-toe theory has an 8-way OR, so its untrained network scores $0.947$ rather than $1$: boards with several near-miss lines fire the OR spuriously. The tic-tac-toe line detectors have three inputs.

\begin{proposition}[Abductive targets are sound local repairs]\label{prop:sound}
Consider a single gate $a$ with target $\tau_a$ compiled as a Boolean AND or OR. Suppose the literal features before and after the repair satisfy the bounds of Prop.~\ref{prop:faithful} at a fan-in and $\varepsilon$ for which the gate realises its Boolean truth function. Suppose the rules of Sec.~\ref{sec:credit} assign a target to its children (for an OR with $\tau=1$, some child is almost yes), and each child attains its assigned target. Then $a$ attains $\tau_a$. When the gate's current output is wrong, the repairs at an OR with $\tau=1$ and at an AND with $\tau=0$ change a single child, which is minimal.
\end{proposition}
\begin{proof}
By cases. AND with $\tau=1$: all children are satisfied, so the AND fires. AND with $\tau=0$: one child is unsatisfied, so it does not fire. OR with $\tau=0$: all children are unsatisfied, so it is off. OR with $\tau=1$: one child is satisfied, so it fires. The guarantee of Prop.~\ref{prop:faithful} turns each logical statement into the thresholded one. A single child is the smallest change that can flip either gate.
\end{proof}
The guarantee is local and conditional. It assumes that each child given a target can attain it, and in the implementation only the units of Sec.~\ref{sec:credit} that are eligible for targets are trained toward them. It does not ensure that targets are compatible when a child has several parents (the later parent's target is used), or that some target exists (an OR may leave its children without one). Nor does it ensure that the network's output equals the logical root, since the output sums the votes of all units. That targets passed through a \emph{wrong} leaf still point it toward the concept its parents need is therefore a hypothesis motivated by this property. The splice experiments are consistent with it but do not test it directly (Sec.~\ref{sec:robust}). It also explains why targets fail when a rule is \emph{missing}. If no child of an OR can explain a positive example, any child-only repair teaches a wrong concept. Induction (Sec.~\ref{sec:induction}) adds the missing child instead.

\begin{proposition}[Cost]\label{prop:cost}
Take $n$ examples, $R$ units participating in repair (including eligible free units), $|E|$ edges of the repair graph, and layers of width $H_\ell$ that read $d_\ell$ inputs. Assigning the targets and gates of a local credit step needs $\Theta(n(R+|E|))$ time and $\Theta(nR)$ memory on top of the forward pass, after a one-time backward pass over at most 64 examples to initialise the feedback weights. For backpropagation, the dense backward pass takes $\Theta(n\sum_{\ell>1}d_\ell H_\ell)$ time. The implementation retains $\Theta(n\sum_\ell H_\ell)$ feature-gradient entries and uses a transient buffer of at most $\Theta(n\max_\ell d_\ell)$ entries for gradients with respect to the layer inputs. The weight update, which both methods perform, costs $\Theta(n\sum_\ell d_\ell H_\ell)$ in either case, and the periodic rewiring and recruitment of Sec.~\ref{sec:plasticity} add to the cost of local credit.
\end{proposition}
\begin{proof}
Targets and gates are computed once per rule edge from stored forward values and per-unit state ($h$, $G$, $T$). The per-gate child arrays have at most $R$ columns. The backward pass multiplies by each weight matrix above the first layer, accumulates one gradient per unit and example, and forms input gradients one layer at a time.
\end{proof}

\begin{proposition}[Rule units stay real]\label{prop:real}
Let a rule unit be compiled with real $W$ and $b$ (Sec.~\ref{sec:units}), and let its output synapse $v$ be real. If every input it reads and every learning signal it receives is real, then $\operatorname{Im}W$ and $\operatorname{Im}b$ remain exactly $0$ at every step of training.
\end{proposition}
\begin{proof}
By induction on the training steps. If $\operatorname{Im}W=\operatorname{Im}b=0$ and $x$ is real, then $\phi=\operatorname{Im}s=0$, so $y=\rho$ is real. Its output contribution $\operatorname{Re}(y\,v)$ and its error signal are real. The local update of Sec.~\ref{sec:credit} has the form $\Delta W\propto m\,x^\top$, where $m$ combines the target term $|d|(t-\rho)$ and the feedback term $d\,g\,\rho(1-\rho)$. The imaginary part of the feedback term is proportional to $\operatorname{Im}(e^{i\phi}g)=\operatorname{Im}(g)=0$. So $m$ is real and $\Delta W$ is real, and so is $\Delta b$. The output synapse moves by $\bar y\,d$, which is real. The eligibility trace that decides where synapses grow is an average of these real updates, and recruited children are connected with real weights. The premises hold in our networks: the network passes features upward as real numbers ($\operatorname{Re}y$ for rule units and the window $f$ for pattern units), and the gated feedback is a derivative of a real logit with respect to real features. Hence no step introduces an imaginary part.
\end{proof}
The real subspace is therefore \emph{invariant} under learning, which is why rule units are observed to stay exactly real (Sec.~\ref{sec:params}). We do not show that it is attracting: the proof gives no convergence claim for a rule unit initialised with an imaginary part. Whether that would let a rule learn a near-match window by itself is left open.

\subsection{The two channels: what each means and why there are two}\label{sec:whycomplex}
\paragraph{What each channel means.} Each unit answers two different questions about an example.
\begin{itemize}
\item \textbf{The verdict} answers \emph{which way does the evidence point?} For a pattern unit it is the angle $\phi=\operatorname{Im}s$, which advances by $2\pi/P$ per matched antecedent at compilation. Pointing to \emph{yes} means the example matches the pattern about as many times as the rule asks, and pointing away means it does not (Prop.~\ref{prop:window}).
\item \textbf{The certainty} answers \emph{how much should this unit be trusted on this example?} It is $\rho=\sigma(\operatorname{Re}s)$, trained toward a local target: whether the unit's vote pushed the network in the right direction.
\end{itemize}
Crossing the two gives the four graded states \emph{yes}, \emph{possibly yes}, \emph{possibly no} and \emph{no}. A rule unit is the special case in which the two questions coincide. How fully the rule is matched is both its vote and its strength ($A=\rho$), so it needs only the real channel (Prop.~\ref{prop:real}).

\paragraph{Why two channels.} Separating \emph{what a unit says} from \emph{how sure it is} lets the certainty steer learning without distorting the vote.
\begin{itemize}
\item \textbf{Stabilising what is right.} A synapse's trust grows when its unit is confident and right, and its learning rate falls accordingly (metaplasticity). Rules that keep being confirmed stop drifting.
\item \textbf{Exploring where unsure.} Uncertain units are the first to grow new synapses (structural plasticity).
\item \textbf{A non-monotone verdict.} A single real threshold is monotone in the evidence, so it cannot express ``about $k$ of $n$''. The rotating verdict can (Prop.~\ref{prop:window}).
\end{itemize}
Both roles are measured. Removing the learned certainty costs 4.7 points (Sec.~\ref{sec:components}). Removing the non-monotone verdict costs about 10 points on promoters, whose leaf patterns are exact-match templates (development ablation). At prediction time, each unit reads only one channel. Rule units read their certainty, which is also their vote. Pattern and free units read their verdict, voting with a constant amplitude, so their certainty serves learning only, and it can be removed after training with identical predictions (Sec.~\ref{sec:params}).

\paragraph{Why write them as one complex number.} For real inputs, a complex weight $W=A+iB$ is exactly two real linear maps, $\operatorname{Re}s=Ax+a$ and $\operatorname{Im}s=Bx+b'$. No complex arithmetic is needed. A trained network recomputed with real arithmetic only gives the same output to within $10^{-12}$ (largest absolute difference $2\times10^{-16}$). The complex form is a compact notation with three conveniences. One Wirtinger expression gives both local derivatives (Prop.~\ref{prop:wirtinger}). The four states are regions of the plane (Fig.~\ref{fig:neuron}). And Euler's identity turns additive evidence into a rotation of the verdict.

\paragraph{What the complex form does not provide.} On promoters, a real non-periodic bump $e^{-\phi^2}$ met the preregistered equivalence criterion (Sec.~\ref{sec:components}). The notation also saves no time or memory over the two real products it stands for.

\section{Experimental design}\label{sec:design}\label{sec:confirm}
\paragraph{Domains.} The data, and the domain theories of promoters, splice, Credit, the Moral Reasoner and Student Loan, are public in the UCI repository~\citep{uci}. The tic-tac-toe and MONK theories follow from the definitions of those problems. The incomplete and corrupted theories are variants we built, as described below.
\begin{itemize}
\item \emph{Promoters}: 106 DNA sequences of 57 nucleotides, with the KBANN theory of 12 sequence templates feeding higher-level rules. Each leaf template specifies an exact match, and its compiled phase unit provides a graded response to partial matches.
\item \emph{Splice junctions}: 3190 sequences of 60 nucleotides in 3 classes, with pattern, stop-codon and ``pattern and not stop'' rules.
\item \emph{Tic-tac-toe}: 958 end-game boards. The exact theory (``x wins = one of 8 lines'') is tested incomplete (no diagonals) and corrupted.
\item \emph{MONK-1/2/3}: artificial problems with exact and incomplete theories fixed in advance. The historical test file contains every attribute combination, including each fit's training examples, and MONK-3 has 6 label conflicts. S11 re-evaluated the MONK cells of S1, S2, S4, S5 and S8 on the combinations not used to train each fit. One verdict changed, in a cell of S1 without confirmatory power (App.~\ref{app:record}). The MONK cells of S3, S9 and S10 are reported on the historical test.
\item \emph{Held out from the development of the method:} Japanese credit screening (125 applicants), with a real theory elicited from credit officers that wrongly accepts 24 of the 40 rejected applicants; the Moral Reasoner (202 cases), a 10-layer theory of blame; and Student Loan (1000 cases). The last two theories are exact on their data, but their compiled networks are not, because of compilation softness (Prop.~\ref{prop:faithful}). Their theories, and the accuracy of their untrained compiled networks, were inspected before S5 was registered. The learner was first run on them in S5.
\end{itemize}
Theories are corrupted in two ways: at the leaves and in the AND/OR structure. At the leaves, each antecedent is deleted with probability $p$, and half of the deleted ones are moved to another value of the same attribute; each rule also gains one spurious antecedent with probability $p$. In the structure, each edge to a lower rule is deleted with probability $p$ (keeping at least one), and each rule gains a wrong edge with probability $p$.

\paragraph{Comparison models.} \emph{Networks trained only on data}: a one-hidden-layer MLP and gradient boosting, tuned by 3-fold inner cross-validation on each training set. \emph{Other uses of the same rules}: backpropagation on our own compiled network, also tuned; KBANN trained with Adam; the same compiled topology with one real channel per unit, trained with Adam; symbolic revision, our hill-climbing implementation of NEITHER's operators; and rule distillation in the style of \citet{hu2016harnessing}, with a fixed rule teacher rather than their iteratively projected one. Our method is never tuned per split: its hyperparameters were fixed on a pilot task and its design on development splits (Sec.~\ref{sec:plasticity}).

\paragraph{Preregistration.} After an exploratory development phase on promoters, splice and tic-tac-toe (App.~\ref{app:dev}), every claim was tested in one of ten preregistered studies, S1--S10. For each study the hypotheses, tests, splits and decision rules were written and time-stamped before it ran, and the analysis used only splits never seen before. Table~\ref{tab:studies} maps the studies. Each claim used one of the following decision rules, fixed in its preregistration.
\begin{itemize}
\item \emph{Superiority:} two-sided Wilcoxon signed-rank tests over 10--40 paired splits, Holm-corrected within the study. The test addresses a shift in the distribution of paired differences, so we report the mean difference and its 95\% percentile-bootstrap interval with it.
\item \emph{Non-inferiority:} the lower bound of that interval stays above a margin fixed in advance, $-.02$ (two points of accuracy), or $-.01$ for pruning. Each cell is judged on its own, without a multiplicity correction. A claim about every cell is the conjunction of the cells.
\item \emph{Equivalence} (S3): the interval lies within $\pm.02$.
\item \emph{Which model reaches a target first} (S7, as revised in S11): a paired sign test, Holm over 18 comparisons.
\end{itemize}
The margins were chosen to be small relative to the effects of interest (5 to 27 points). They do not come from the cost of an error in an application. Holm's correction controls errors within each study, not across the paper.
\begin{table}[t]\centering\small
\caption{The preregistered studies. Splits are new for each study, except in S11, which re-analyses earlier splits. Version: v1.0.0 trains for a fixed budget of 2000 steps, and v1.1.0 adds stopping (Sec.~\ref{sec:plasticity}). S4 and S5 tested candidate variants of v1.0.0 that were not adopted.}\label{tab:studies}
\footnotesize\begin{tabular}{@{}lp{0.35\textwidth}llp{0.34\textwidth}@{}}\toprule
study & question & version & splits & outcome\\\midrule
S1 & first confirmatory pass: local credit vs.\ tuned backpropagation; MONK as an unseen domain & v1.0.0 & 10 & design error (App.~\ref{app:record}); MONK limitation found\\
S2 & corrected replication of S1 & v1.0.0 & 20 & 5 of 5 confirmed\\
S3 & remaining claims: KBANN, GBDT, structure, induction, components, periodic form & v1.0.0 & 20 & 8 of 8 confirmed; memory saving not confirmed\\
S4 & candidate: skill-scaled learning rate and a gate that grows with $n$ & candidate & 40 & 6 of 6 confirmed; adoption rule failed (MONK-2 incomplete)\\
S5 & candidate: + exception induction; three held-out domain theories & candidate & 40 & 5 of 7 confirmed; held-out gain not confirmed; not adopted\\
S6 & parameters, other uses of the rules, sensitivity, cost per step & v1.0.0 & 40 & 10 of 12 confirmed; cost savings not confirmed\\
S7 & examples and computation to reach 80/85/90\% & v1.0.0 & 40 & 23 of 36 confirmed (examples 17 of 18; 18 of 18 in S11)\\
S8 & stopping once the training predictions stabilise & both & 40 & efficiency 15 of 16; exact-theory gain and time to target confirmed; adopted\\
S9 & pruning after training & v1.1.0 & 40 & exact reduction confirmed; 50\% in every domain not confirmed (7 of 9)\\
S10 & one channel plus pruning & v1.1.0 & 40 & confirmed, 45 of 45\\
S11 & re-analysis after review: MONK on disjoint tests, S7 controls and revised analysis, corrected tests & as revisited & earlier & one S1 MONK cell changed; S7 18 of 18; corrected tests not significant\\\bottomrule
\end{tabular}\end{table} A claim enters the paper as confirmed only if its preregistered test passed. App.~\ref{app:record} lists every study, its outcome, the decisions taken between studies, and a design error in S1 together with its correction. After a scientific review, a further preregistered study, S11, re-analysed earlier splits: MONK on disjoint test sets, control arms and a revised analysis for S7, and corrected tests for the headline claims. It ran no new method.

\paragraph{Scope of inference.} Each split resamples one fixed benchmark. The tests and intervals therefore describe variation over re-splitting that benchmark, conditional on its data, not over new samples from the population it was drawn from. As a sensitivity analysis, preregistered as descriptive, we computed the corrected resampled $t$-test~\citep{nadeau2003} for seven headline contrasts: S2 on splice, and S6 on promoters and splice against the same-size MLP and the one-channel network. The test replaces the factor $1/J$ that multiplies the variance of the $J$ paired differences by $1/J+n_{\text{test}}/n_{\text{train}}$, an approximation that accounts for the overlap between splits. Here the added term is between 4 and 50, because the training sets are small and the test sets large. None of the seven differences, of 5 to 27 points, was significant by it ($p=.25$ to $.82$). It was not applied to the crossing comparisons of S7. The claims of this paper are about these benchmarks.

\paragraph{Method versions.} S1--S7 used the method with a fixed budget of 2000 training steps. S8 tested stopping once the training predictions stabilise, and stopping was then adopted. S9 and S10 use the final method described in Sec.~\ref{sec:method}. Two candidate modifications tested in S4 and S5 were not adopted. They are reported where relevant.

\section{Results}\label{sec:results}\label{sec:exp}
\subsection{How much data does a theory save?}\label{sec:data}\label{sec:speed}
Study S7 measured, for each of 40 new splits with nested training sets, the smallest number of examples with which each approach reaches 80, 85 and 90\% test accuracy (Fig.~\ref{fig:curves}, Table~\ref{tab:speed}). We report the revised analysis of S11: the first crossing observed on the grid, a paired sign test on which model crosses first, and on promoters a test set of 31 sequences fixed across $n$ (in S7 it shrank as $n$ grew).
\begin{table}[t]\centering\small
\caption{Study S7, revised analysis (S11): median over 40 new splits of the first $n$ on the grid at which test accuracy reaches each target (ours vs.\ tuned MLP / tuned GBDT). $^\dagger$: ours crosses first in significantly more splits (paired sign test, Holm over 18). Splits that never reach a target count as beyond the grid; where fewer than 40 reach it, the number that do is given in parentheses. A median is a first crossing observed on the benchmark's grid of sizes, not an estimate of the examples needed on new data. CPU time is discussed in the text.}\label{tab:speed}
\begin{tabular}{lccc}\toprule
domain & 80\% & 85\% & 90\%\\\midrule
splice & 10 vs.\ 100$^\dagger$ / 50$^\dagger$ & 20 vs.\ 200$^\dagger$ / 75$^\dagger$ & 75 vs.\ 500$^\dagger$ / 100$^\dagger$\\
promoters & 10 vs.\ 30$^\dagger$ / 30$^\dagger$ & 10 vs.\ 50$^\dagger$ (38) / 50$^\dagger$ (37) & 10 vs.\ 62.5$^\dagger$ (28) / 75$^\dagger$ (32)\\
Moral Reasoner & 10 vs.\ 30$^\dagger$ / 20$^\dagger$ & 10 vs.\ 50$^\dagger$ / 20$^\dagger$ & 10 vs.\ 75$^\dagger$ (35) / 40$^\dagger$\\
tic-tac-toe (incompl.) & 30 vs.\ 75 / 150 & 50 vs.\ 75 / 200 & 100 vs.\ 100 / 200\\\bottomrule
\end{tabular}\end{table}
\begin{itemize}
\item In all 18 confirmatory comparisons, the rule-compiled network reached the target first in significantly more splits, with 1.3 to 10 times fewer examples at the median (median ratio 5). On promoters and the Moral Reasoner, 10 examples reach 90\%. The MLP needs a median of 62.5 and 75, and on promoters it never gets there in 12 of 40 splits. The closest case is splice at 90\% against gradient boosting (75 against 100 examples), where gradient boosting crossed first in 10 of 40 splits. The original analysis of S7 had confirmed 17 of 18, with this comparison not significant.
\item With an incomplete theory (tic-tac-toe, descriptive), the compiled network is first to 80 and 85\% and ties the MLP at 90\%. In mean accuracy, the MLP overtakes it at 100 examples and gradient boosting at 300.
\item On Credit, whose theory is itself only 79\% accurate, the compiled network reached 80\% in 23 of 40 splits, the MLP in 15 and gradient boosting in 11. It was the only model to reach 80\% in 5 of 40 splits. The symbolic theory averages 80.1\% on the $n=20$ test sets (Table~\ref{tab:decomp}), and at that size it scores above all trained models.
\end{itemize}
S7 used the fixed training budget. On the new S8 splits, stopping left the median first crossings unchanged on promoters and the Moral Reasoner. On splice, the 80\% crossing stayed at 20 examples, the 85\% crossing rose from 20 to 30, and the 90\% crossing rose from 75 to 150. These are still below the MLP's 200 and 500 measured in S7, on other splits, so this comparison is descriptive.

\paragraph{Where the saving comes from (S11, descriptive).} Table~\ref{tab:decomp} separates the parts of the compiled network on the S7 splits. The theory-alone evaluator passes binary rule outputs, using a positive cosine to decide whether a promoters pattern fires. The compiled network is evaluated before any weight update, with the promoters readout bias centred on the training inputs.
\begin{itemize}
\item On splice, compilation alone is no better than the theory (.62). Local credit adds 24 points at $n=20$, backpropagation on the same network 13.
\item On promoters, compilation adds 9 points to the theory and training 5 more. Backpropagation on the same network does as well as local credit.
\item On the Moral Reasoner, tic-tac-toe and Credit, the theory alone was more accurate than every trained model at 10 and 20 examples. There the comparison with models trained only on data measures what the theory is worth, not what learning adds. On the Moral Reasoner, training only recovers part of the accuracy lost in compilation (Prop.~\ref{prop:faithful}).
\end{itemize}
The examples saved are therefore mostly the theory's. The measured gains of local credit over backpropagation on the same network occur on splice, including under corruption (Sec.~\ref{sec:robust}).
\begin{table}[t]\centering\small
\caption{Study S11: mean test accuracy at $n=20$ on the S7 splits (40; promoters on a fixed test set). Theory alone: the rules applied symbolically. Compiled: our network before any weight update. Fixed training budget, as in S7.}\label{tab:decomp}
\begin{tabular}{lcccccc}\toprule
domain & theory alone & compiled & ours & bp (same net) & MLP & GBDT\\\midrule
splice & .626 & .618 & .854 & .743 & .592 & .628\\
promoters & .806 & .894 & .940 & .943 & .754 & .729\\
Moral Reasoner & 1.000 & .898 & .963 & .983 & .751 & .809\\
tic-tac-toe (incompl.) & .825 & .823 & .773 & .793 & .624 & .621\\
credit & .801 & .799 & .740 & .753 & .694 & .694\\\bottomrule
\end{tabular}\end{table}

\subsection{How many parameters does the knowledge need?}\label{sec:params}\label{sec:resources}
Parameters are counted as trainable real numbers.
\begin{table}[t]\centering\small
\caption{Study S6: accuracy and trainable real parameters (40 new splits). mlp\,$\times K$: one hidden layer with about $K$ times our parameter count (integer widths), tuned. One channel: our compiled topology with one real sigmoid channel per unit, tuned Adam. Revision: symbolic hill climbing with NEITHER-MofN operators. Distillation: rule distillation~\citep{hu2016harnessing}. $^\dagger$: our method better after Holm.}\label{tab:resources}
\resizebox{\textwidth}{!}{\begin{tabular}{lccccccc}\toprule
cell & ours & mlp\,$\times1$ & mlp\,$\times16$ & one channel & revision & distillation & tuned bp (same net)\\\midrule
promoters, $n=20$ & .922 (2326) & .704$^\dagger$ & .717 (37k) & .770$^\dagger$ (1164) & .774$^\dagger$ (113) & .740$^\dagger$ & .931\\
splice, $n=20$ & .839 (3981) & .569$^\dagger$ & .578 (64k) & .666$^\dagger$ (1991) & .758$^\dagger$ (139) & .554$^\dagger$ & .724\\
tic-tac-toe incompl., $n=100$ & .900 (298) & .936 & .964 (4.7k) & .896 (149) & .878 (32) & .973 & .895\\
credit, $n=40$ & .772 (350) & .742$^\dagger$ & .750 (5.6k) & .789 (175) & .767 (39) & .755 & .778\\
moral, $n=50$ & .981 (1432) & .867$^\dagger$ & .874 (23k) & .999 (717) & 1.000 (80) & .828 & .994\\\bottomrule
\end{tabular}}\end{table}
\begin{itemize}
\item \textbf{At equal size (S6).} On 4 of 5 domains, the compiled network was 3 to 27 points more accurate than a tuned MLP with approximately the same number of counted parameters (within 3\%; 3886 against 3981 on splice). On those four, an MLP with 16 times as many parameters was still worse (Table~\ref{tab:resources}). The exception is tic-tac-toe with an incomplete theory. These counts gave rule synapses two parameters each, which overstates our size (Sec.~\ref{sec:whycomplex}).
\item \textbf{After training: one channel (S9).} With the certainty channel of pattern and free units removed, predictions were identical in all 360 runs, with 33--48\% fewer parameters.
\item \textbf{After training: pruning (S9).} Removing the weakest 50\% of the synapses without retraining kept accuracy within one point on 7 of 9 conditions, so the preregistered claim for every condition was not confirmed. Promoters lost 3.8 points, and Credit's interval crossed the margin.
\item \textbf{After training: one channel plus pruning (S10).} At each fixed pruning fraction, reducing rule units to their single real channel changed accuracy by exactly zero (45 of 45 condition--fraction pairs met the preregistered non-inferiority criterion). The smallest evaluated networks meeting the one-point non-inferiority criterion kept 8--44\% of the trained parameters (Table~\ref{tab:prune}). For promoters and tic-tac-toe, 25\% was the largest passing fraction in the contiguous sequence.
\end{itemize}
These sizes are descriptive. For each condition we report the largest fraction, contiguous from zero on the tested grid (25, 50, 75, 90 and 95\%), whose interval passed the criterion on the same evaluations used to report it, so a pruning rule for deployment would need validation on held-out data. The criterion bounds the mean accuracy difference. It does not show that every split or every prediction is preserved, or that the pruned network keeps the same rules. The nine conditions count splice twice ($n=20$ and $n=100$). The counts are of parameters: the implementation stores dense masked matrices, so it does not save memory by itself.
\begin{table}[t]\centering\small
\caption{Study S10: the smallest evaluated networks whose paired mean accuracy difference from the unpruned network had a 95\% interval with lower bound above $-.01$ (40 new splits, final method). Pruning removes the weakest synapses after training, without retraining; the fraction removed is the largest one, contiguous from zero on the grid 25/50/75/90/95\%, that passed. Rule units are reduced to their single real channel. Descriptive.}\label{tab:prune}
\setlength{\tabcolsep}{3pt}\begin{tabular}{@{}lcccc@{}}\toprule
domain & Base accuracy & trained parameters & synapses removed & parameters kept\\\midrule
splice, $n=100$ & .898 & 3970 & 90\% & 313 (8\%)\\
splice, $n=20$ & .820 & 3970 & 75\% & 596 (15\%)\\
Moral Reasoner, $n=50$ & .987 & 1437 & 90\% & 187 (13\%)\\
Student Loan, $n=50$ & .999 & 550 & 75\% & 121 (22\%)\\
credit, $n=40$ & .777 & 342 & 50\% & 124 (36\%)\\
MONK-1 / MONK-2, $n=20$ & .897 / .995 & 190 / 194 & 50\% & 72 / 72 (37--38\%)\\
promoters, $n=20$ & .938 & 2311 & 25\% & 909 (39\%)\\
tic-tac-toe, $n=100$ & .905 & 292 & 25\% & 128 (44\%)\\\bottomrule
\end{tabular}\end{table}

\subsection{How much computation does learning take?}\label{sec:compute}
\begin{itemize}
\item \textbf{Per step (S6).} On synthetic layered theories of 30 to 1000 rules, local credit used about 6\% \emph{more} peak memory than backpropagation on the same network, and 1.4 to 2.4 times the time per step. Neither preregistered saving was confirmed. Prop.~\ref{prop:cost} counts only the credit-assignment work. The forward pass and the weight update, which both methods need, dominate. The resource saving of this method is therefore in data and parameters, not in the cost of a training step.
\item \textbf{To a target (S7, revised in S11).} Counting the cumulative computation over the grid up to the first crossing, hyperparameter searches included, the compiled network needed less than a tuned MLP everywhere (median 3 to 19 CPU seconds against 30 to 58). Tuned gradient boosting needed less than the compiled network on the Moral Reasoner (3 to 5 seconds against 13), at 90\% on splice and at 80\% on promoters, and about the same otherwise. The original analysis counted only the run at the crossing, which is also the endpoint of S8 below. Medians are over the splits in which each model reaches the target, so they can rest on different splits.
\item \textbf{Stopping once the training predictions stabilise (S8).} In S7, with 20 examples, the compiled network had already reached 80\% at the first checkpoint, step 50, on promoters in 40 of 40 splits and on splice in 25 of 40. On splice, 34 of 40 reached 80\% at some checkpoint. Most of a 2000-step budget therefore came after that point. Stopping once the training predictions stabilise (Table~\ref{tab:stop}) cut computation by 1.5 to 9.9 times, at least twofold in 15 of 16 cells. Accuracy was non-inferior in 15 of 16 cells. Measured as the CPU of the single run at the crossing, the targets of S7 were reached with 2.9 to 9.9 times less computation (9 of 9 comparisons confirmed).
\end{itemize}
\begin{table}[t]\centering\small
\caption{Study S8: stopping once the training predictions stabilise, against the fixed budget of 2000 steps (40 new splits). Accuracy, difference with 95\% CI, and median CPU saving. MONK rows on the historical test; on test sets disjoint from training the differences are $+.022$ to $+.036$ (exact) and $-.005$ to $+.025$ (incomplete), App.~\ref{app:record}.}\label{tab:stop}
\resizebox{\textwidth}{!}{\begin{tabular}{lcccc}\toprule
cell & fixed & stopping & difference [95\% CI] & CPU saving\\\midrule
splice, $n=20$ / $100$ & .850 / .904 & .818 / .899 & $-.033$ [$-.040,-.025$] / $-.005$ & 8.6$\times$ / 4.3$\times$\\
promoters, $n=20$ & .927 & .926 & $-.001$ [$-.011,.008$] & 9.8$\times$\\
tic-tac-toe incompl., $n=100$ / $300$ & .911 / .944 & .909 / .939 & $-.001$ / $-.005$ & 2.8$\times$ / 1.5$\times$\\
credit, $n=40$ & .772 & .781 & $+.009$ [$.002,.015$] & 2.3$\times$\\
Moral Reasoner, $n=20$ / $50$ & .957 / .976 & .973 / .987 & $+.016$ / $+.011$ & 9.8$\times$ / 9.9$\times$\\
Student Loan, $n=20$ / $50$ & .960 / .986 & .989 / .998 & $+.029$ / $+.012$ & 9.7$\times$ / 9.8$\times$\\
MONK exact (1/2/3), $n=20$ & .958 / .965 / .951 & .979 / .999 / .974 & $+.021$ to $+.034$ & 9.8--9.9$\times$\\
MONK incomplete (1/2/3), $n=20$ & .896 / .658 / .929 & .892 / .664 / .953 & $-.005$ to $+.025$ & 4.0--9.8$\times$\\\bottomrule
\end{tabular}}\end{table}

\subsection{What if the rules are wrong or incomplete?}\label{sec:robust}
\begin{figure}[t]\centering
\begin{tikzpicture}
  \node[font=\scriptsize, anchor=south] at (0.75,2.35) {true rule};
  \fill[cblue!0] (0,2) rectangle +(0.5,-0.5);
  \fill[cblue!0] (0.5,2) rectangle +(0.5,-0.5);
  \fill[cblue!0] (1,2) rectangle +(0.5,-0.5);
  \fill[cblue!62] (0,1.5) rectangle +(0.5,-0.5);
  \node[font=\tiny] at (0.25,1.25) {4.0};
  \fill[cblue!62] (0.5,1.5) rectangle +(0.5,-0.5);
  \node[font=\tiny] at (0.75,1.25) {4.0};
  \fill[cblue!62] (1,1.5) rectangle +(0.5,-0.5);
  \node[font=\tiny] at (1.25,1.25) {4.0};
  \fill[cblue!0] (0,1) rectangle +(0.5,-0.5);
  \fill[cblue!0] (0.5,1) rectangle +(0.5,-0.5);
  \fill[cblue!0] (1,1) rectangle +(0.5,-0.5);
  \draw[gray] (0,0.5) grid[step=0.5] (1.5,2);
  \node[font=\scriptsize, anchor=south] at (3.15,2.35) {compiled};
  \fill[cblue!0] (2.4,2) rectangle +(0.5,-0.5);
  \fill[cblue!0] (2.9,2) rectangle +(0.5,-0.5);
  \fill[cblue!0] (3.4,2) rectangle +(0.5,-0.5);
  \fill[cblue!0] (2.4,1.5) rectangle +(0.5,-0.5);
  \fill[cblue!62] (2.9,1.5) rectangle +(0.5,-0.5);
  \node[font=\tiny] at (3.15,1.25) {4.0};
  \fill[cblue!62] (3.4,1.5) rectangle +(0.5,-0.5);
  \node[font=\tiny] at (3.65,1.25) {4.0};
  \fill[cblue!0] (2.4,1) rectangle +(0.5,-0.5);
  \fill[cblue!0] (2.9,1) rectangle +(0.5,-0.5);
  \fill[cblue!62] (3.4,1) rectangle +(0.5,-0.5);
  \node[font=\tiny] at (3.65,0.75) {4.0};
  \draw[gray] (2.4,0.5) grid[step=0.5] (3.9,2);
  \node[font=\scriptsize, anchor=south] at (5.55,2.35) {trained};
  \fill[cblue!0] (4.8,2) rectangle +(0.5,-0.5);
  \fill[cblue!0] (5.3,2) rectangle +(0.5,-0.5);
  \fill[cblue!29] (5.8,2) rectangle +(0.5,-0.5);
  \node[font=\tiny] at (6.05,1.75) {1.9};
  \fill[cblue!0] (4.8,1.5) rectangle +(0.5,-0.5);
  \fill[cblue!54] (5.3,1.5) rectangle +(0.5,-0.5);
  \node[font=\tiny] at (5.55,1.25) {3.4};
  \fill[cblue!69] (5.8,1.5) rectangle +(0.5,-0.5);
  \node[font=\tiny] at (6.05,1.25) {4.5};
  \fill[cblue!0] (4.8,1) rectangle +(0.5,-0.5);
  \fill[cblue!0] (5.3,1) rectangle +(0.5,-0.5);
  \fill[cblue!61] (5.8,1) rectangle +(0.5,-0.5);
  \node[font=\tiny] at (6.05,0.75) {3.9};
  \draw[gray] (4.8,0.5) grid[step=0.5] (6.3,2);
  \node[font=\scriptsize, align=center, anchor=north] at (3.15,0.35) {(a) evidence weights $\operatorname{Re}W$ of the inputs ``x in square'',\\ rule ``x wins the middle row''};
\end{tikzpicture}\hspace{0.8em}
\begin{tikzpicture}
\begin{axis}[width=0.42\textwidth, height=4.4cm, ybar, bar width=7pt, ymin=0, ymax=4.6,
  symbolic x coords={kept,deleted,spurious}, xtick=data, tick label style={font=\scriptsize},
  ylabel={mean $\operatorname{Re}W$}, ylabel style={font=\scriptsize}, axis lines=left,
  legend style={font=\scriptsize, draw=none, at={(0.98,0.98)}, anchor=north east}, enlarge x limits=0.25,
  title={(b) all corrupted rules, 462 antecedents}, title style={font=\scriptsize}]
  \addplot[fill=gray!40, draw=none] coordinates {(kept,4.00) (deleted,0.00) (spurious,4.00)};
  \addplot[fill=cblue, draw=none] coordinates {(kept,3.46) (deleted,0.45) (spurious,2.61)};
  \legend{compiled, trained}
\end{axis}
\end{tikzpicture}
\caption{What local training does to a corrupted rule (tic-tac-toe, exact theory with leaf corruption .3, $n=300$, fixed training budget; descriptive, development splits). (a) The example is chosen by a fixed rule: the first corrupted rule of the first split with both a deleted and a spurious antecedent. Squares are numbered 0--8 row by row. Corruption removed ``x in square 3'' and added ``x in square 8''. Training barely weakens the spurious antecedent (4.0 to 3.9) and does not recover the deleted one. Instead it grows ``x in square 2'' (1.9) and ``blank in square 6'' (1.2, not shown). (b) Over all 118 corrupted rules, spurious antecedents lose a third of their weight (4.00 to 2.61) and deleted ones barely return (0.00 to 0.45). Test accuracy rises from 65.8\% to 86.1\%. The network compensates for a wrong rule more than it repairs it.}
\label{fig:repair}
\end{figure}
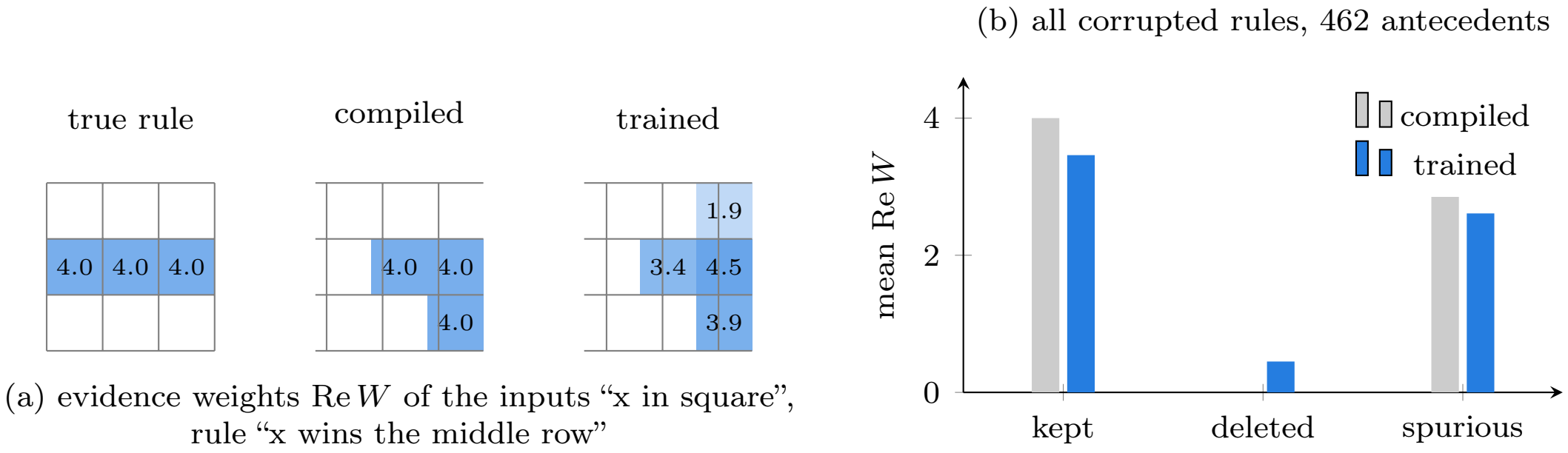

\begin{itemize}
\item \textbf{Wrong antecedents.} With the splice antecedents corrupted at the leaves with probability .3, the compiled network trained by local credit scores 12.7 points above tuned backpropagation on the same network (S2: reference method, fixed training budget, 20 examples). Two candidate variants that were not adopted gave 15.7 (S4) and 14.0 (S5) points under the same conditions. Prop.~\ref{prop:sound} motivates, but does not prove, the explanation that a wrong rule receives a useful target from the rules above it.
\item \textbf{What training does to a wrong rule} (descriptive; tic-tac-toe, $n=300$, development splits). Training mostly weakens spurious antecedents and adds compensating ones, and it rarely restores a deleted antecedent (Fig.~\ref{fig:repair}). The network compensates for a wrong rule more than it repairs it. This analysis was not repeated on splice.
\item \textbf{Wrong structure.} With splice structure corrupted at probability .3, the compiled network is 7.0 points above backpropagation at $n=20$ (S3).
\item \textbf{Missing rules.} Growing missing rules (Sec.~\ref{sec:induction}) adds 1.0 point on tic-tac-toe with incomplete rules at $n=300$ (S3). In a separate comparison at $n=100$, the method was non-inferior to tuned backpropagation.
\item \textbf{Missing exceptions.} MONK-2's incomplete theory lacks an exception (``and not three''), and the method was 5 points behind tuned backpropagation there (S4). An operator that adds an exception from the theory's own vocabulary, NEITHER's specialisation used as credit, turned this into an 11-point advantage (S5). It did not help on the held-out Credit theory. That theory's missing exception (``fewer than three years in the company'') is not a concept of the theory, so the operator could not find it. The operator was therefore not adopted.
\end{itemize}
These robustness results were obtained with the fixed training budget. Stopping was not tested on corrupted theories. Since stopping costs accuracy where a theory must be repaired from few examples (Table~\ref{tab:stop}), it may reduce this advantage.

\subsection{New domains, and where the method loses}\label{sec:generality}
\begin{itemize}
\item \textbf{Held-out theories (S5, with the candidate variant of that study).} On Credit and the Moral Reasoner, the compiled network was non-inferior to tuned backpropagation. On Student Loan it was 4.6 points worse at $n=20$: an OR of five children compiles softly (Prop.~\ref{prop:faithful}), and backpropagation corrects that faster. In the descriptive comparison, the local-credit candidate scored 4 to 29 points above tuned gradient boosting, and tuned backpropagation on the compiled network scored 4 to 34 points above it.
\item \textbf{MONK with very few examples.} On MONK-2 exact and MONK-3 incomplete at $n=20$, the fixed-budget method was 1.4 and 3.3 points worse than tuned backpropagation (S2, unchanged on test sets disjoint from training). Tuned backpropagation picks a small learning rate that preserves the compiled theory, while 2000 steps of training damage it. Stopping limits this damage: on exact theories it \emph{raised} accuracy by 2.1--3.4 points on MONK, and on the held-out Moral Reasoner and Student Loan by 1.6 and 2.9 points, as predicted (S8, confirmed).
\item \textbf{Incomplete theories with more data.} On tic-tac-toe, models trained only on data overtake the compiled network from about 100 examples (S1, S7).
\end{itemize}

\subsection{Which components matter?}\label{sec:components}
\begin{itemize}
\item \textbf{Rule targets.} Removing them reduced accuracy by 11.4 points on clean splice at $n=20$ (S3).
\item \textbf{Learned certainty.} Removing it reduced accuracy by 4.7 points on promoters at $n=10$ (S3).
\item \textbf{The periodic form is not:} on promoters, replacing the upward phase feature by a non-periodic bump $e^{-\phi^2}$ met the preregistered equivalence margin of $\pm.02$ at all three sizes tested (S3; every interval lay within $\pm.011$).
\item \textbf{The two-channel pipeline scored higher on the two DNA benchmarks.} With tuned gradient training on both networks (S6, exploratory; our backpropagation update on the two-channel network and Adam on the one-channel one, so the optimisers differ), two channels were more accurate than one by 16.1 points on promoters and 5.8 on splice. They were as accurate or slightly less accurate on the purely logical theories (tic-tac-toe, Credit, Moral Reasoner).
\item \textbf{Sensitivity.} Halving or doubling the learning rate, the training budget or the prior trust in the rules changed accuracy by at most .021. Accuracy was non-inferior in 23 of 24 cases (S6).
\end{itemize}
In the development ablation (App.~\ref{app:dev}), removing metaplasticity reduced accuracy on splice. Removing structural plasticity reduced accuracy by 0.8 points on clean splice at $n=500$.

\subsection{Other ways of using the same rules}\label{sec:alternatives}
The compiled network was 7.9 points more accurate than tuned KBANN on promoters at $n=10$ (S3), and by 11.0--11.9 points in later replications (S4, S5). On the DNA theories it was 8 to 29 points more accurate than three further alternatives (S6, Table~\ref{tab:resources}): the same topology with one real channel, symbolic revision with NEITHER's operators, and rule distillation. On the small logical theories (Credit, Moral Reasoner) it was not more accurate than symbolic revision, which there needs only 39 to 80 numbers.

\section{Discussion}\label{sec:discussion}
\paragraph{What a theory is worth.} Measured in data, a useful theory was worth up to a 10-fold reduction (median 5-fold) in the labelled examples needed to first reach a given accuracy on these benchmarks. At 10 to 20 examples the theory's own accuracy contributes substantially (Table~\ref{tab:decomp}), although these controls do not estimate what share of the reduction it explains. Learning matters when the theory must be repaired. Measured in parameters, it replaced capacity that a 16 times larger MLP did not recover from few examples. After training, on the fractions tested, the knowledge fitted in 8 to 44\% of the parameters used to learn it (descriptive). Local credit increased the measured computation per step. The value of a theory lies in the data it saves, which in the domains that have theories is usually the expensive part.

\paragraph{Why logic may be a robust credit signal.} Backpropagation assigns credit through the network's own weights, so a wrong rule receives a gradient shaped by its own error. Abductive credit assigns it through the logic of the rules above. When those are right, a wrong rule is told what it should have computed (Prop.~\ref{prop:sound}), and this is where the method gains most over backpropagation on the same network. The explanation is a hypothesis: the experiments measure the gain, not its cause. The same logic fails in a predictable way when a concept is missing altogether. It cannot target what the theory cannot name, as the Credit theory showed.

\paragraph{Why more training can hurt.} A network compiled from an exact theory starts close to it but not on it, because compilation is soft (on the Moral Reasoner, .898 against 1.000, Table~\ref{tab:decomp}). A few steps of training can undo some of that softness, but many steps on a handful of examples can move the network away from the theory. Tuned backpropagation picks a small learning rate, and our method stops once its training predictions stop changing. With stopping, accuracy on exact theories rose, and the computation spent fell up to tenfold. This account fits the measurements, but it was not tested directly. The cost appears in the opposite case, a deep theory that must be repaired from very few examples, where the repair needs the extra steps.

\paragraph{When to use it.} The method is suited to problems with expert rules expressible as conditions on observed attributes, few labelled examples, and rules that may be imperfect. Examples are clinical criteria, sequence motifs, eligibility and underwriting rules, and fault diagnosis. It is not suited to raw perceptual data, to problems with plentiful labels, or to rules too incomplete to guide learning. Compiling human rules also compiles their biases: the Credit theory explicitly treats applicants differently by sex. In practice, rules should be audited before use.

\section{Limitations}\label{sec:limits}
\begin{itemize}
\item The benchmarks are small, propositional and mostly from the 1990s, and the largest theory has 23 rules. Scaling to larger and relational theories is open.
\item Training is not cheaper per step than backpropagation, and our implementation stores dense masked matrices, so it does not turn sparsity into savings.
\item Stopping costs accuracy where a deep theory must be repaired from very few examples (splice, $n=20$, $-3.3$ points), and it was not tested on corrupted theories.
\item With the incomplete tic-tac-toe theory, the MLP and gradient boosting overtake the compiled network at larger training sizes.
\item At the smallest sample sizes, the theory's own accuracy contributes substantially to the advantage over models trained only on data. On the same compiled network, local credit led on splice, while tuned backpropagation led on two low-data MONK conditions.
\item The examples needed are first crossings on each benchmark's grid of sizes. A budget chosen on validation data and evaluated once on untouched data was not measured.
\item The comparisons with the one-channel network and with rule distillation compare configured pipelines: each changes more than one factor at a time.
\item The rules of the held-out domains were inspected before their study. Only the learner was held out.
\item Inference is over re-splits of fixed benchmarks. With a test corrected for the overlap between splits, none of the seven tested accuracy contrasts was significant (Sec.~\ref{sec:design}).
\item The S5 exception operator was restricted to the theory's vocabulary and did not recover the missing Credit exception.
\item On small logical theories, symbolic revision with NEITHER's operators is as accurate with far fewer numbers.
\item Training compensates for a wrong rule more than it repairs it, so trained rules are less readable than the theory they started from.
\item Some design choices (the sharpness $q$, the threshold $\delta$, the restriction of induction to ORs) were made on development splits of promoters, splice and tic-tac-toe. Claims rest on the preregistered studies, which used new splits, and in part new domains.
\end{itemize}

\section{Conclusion}\label{sec:conclusion}
A compiled theory can initialise a network and supply local training targets for its rule units. Used this way, a network built from a domain's rules first reaches a given accuracy with up to 10 times fewer labelled examples than a network trained only on data. A substantial part of that advantage comes from the theory itself. Local credit improved accuracy over tuned backpropagation on the same splice network with the original theory and with corrupted antecedents. In the pruning study, configurations using a fraction of the trained parameter count met the accuracy criterion. The advantage is the data saved, not the cost of each training step, and it narrows at larger training sizes in the measured curves. All of this holds on small public benchmarks, under re-splitting.

\paragraph{Reproducibility.} \sloppy The code, data, preregistrations and raw results are available from the author on request, and will be released in a public repository with the next version of this paper. The reproduction script reruns the study scripts and writes their outputs. The preregistrations were committed before their study runs. S2--S11 also have dedicated preregistration tags. The repository records commit order.

\paragraph{Use of generative AI.} Generative AI tools (Anthropic's Claude and OpenAI's Codex) were used to write and run code, to edit the text, and for an internal review of the manuscript. The author designed the method and the studies, checked every result against the preregistered analyses, and takes full responsibility for the content.

\appendix
\section{Preregistration record}\label{app:record}
Table~\ref{tab:studies} lists the eleven studies. Each preregistration was committed before its study ran. S2--S11 also have dedicated preregistration tags. S1--S10 used splits never used before; S11 re-analysed earlier splits.

\paragraph{Design error in S1, and its correction.} With 10 splits, the smallest attainable two-sided Wilcoxon $p$ ($1.95\times10^{-3}$) is above Holm's first threshold for 28 tests ($1.79\times10^{-3}$). No primary test of S1 could therefore reach significance, and by our own rule its superiority claims were not confirmed. S1 is reported as a first verification pass (Table~\ref{tab:confirm}). S2 replicated its main tests on 20 new splits with a family of 5, and all five were confirmed: splice $+7.3$ points at $n=20$ and $+4.9$ at $n=100$; with leaf corruption $+12.7$; and the MONK limitation, $-1.4$ and $-3.3$ points.
\begin{table}[t]\centering\small
\caption{Study S1: local minus tuned backpropagation on the same network (10 new splits; the design error is discussed in App.~\ref{app:record}). NI: non-inferiority margin $-0.02$.}\label{tab:confirm}
\resizebox{\textwidth}{!}{\begin{tabular}{llccc}\toprule
domain, theory & $n$ & diff. & 95\% CI & splits favouring local\\\midrule
splice, correct & 20 / 50 / 100 & $+.103$ / $+.087$ / $+.043$ & all above 0 & 10/10 each\\
splice, leaf corruption .3 & 20 / 100 & $+.171$ / $+.162$ & $[.129,.221]$ / $[.127,.196]$ & 10/10 each\\
promoters & 10 / 20 & $-.004$ / $+.003$ & within $\pm.022$ & --\\
tic-tac-toe, incomplete & 50 / 100 / 300 & $+.014$ / $+.002$ / $-.023$ & 300: $[-.031,-.015]$ & --\\
MONK, $n\ge50$ (12 conditions) & 50 / full & $-.015$ to $+.001$ & within NI margin or inconclusive & --\\
MONK-1 exact / MONK-2 exact / MONK-3 incomplete & 20 & $-.061$ / $-.069$ / $-.063$ & entirely below $-.02$ & --\\\bottomrule
\end{tabular}}\end{table}

\paragraph{MONK on disjoint test sets (S11).} S11 re-ran every MONK cell of S1, S2, S4, S5 and S8 with the same seeds, methods and tuning, and measured accuracy on the attribute combinations not used to train each fit. Tables~\ref{tab:confirm},~\ref{tab:v4} and~\ref{tab:v5} keep the historical full-test values. One verdict changed: in S1, MONK-1 incomplete with $n=50$ moved from within the margin (lower bound $-.0199$) to inconclusive ($-.0230$). S1 had no confirmatory power (above), so no claim rests on that cell. The MONK cells of S3, S9 and S10 were not re-evaluated.
\begin{itemize}
\item S1, $n=20$: $-.064$ / $-.072$ / $-.064$ (MONK-1 exact / MONK-2 exact / MONK-3 incomplete), still entirely below $-.02$. With $n\ge50$: $-.015$ to $+.001$.
\item S2: $-1.4$ and $-3.3$ points, as on the full test, and both remain confirmed in their original Holm family. At $n=20$ the training examples are a small part of the 432 combinations.
\item S4, MONK-2 incomplete: $-.052$ $[-.070,-.034]$, not shown. The other five cells remain non-inferior.
\item S5: K3 $+.143$ and K4 $+.113$, both still significant (Wilcoxon $p<10^{-6}$). MONK-3 exact and incomplete: $-.017$ $[-.033,-.003]$ and $-.032$ $[-.054,-.014]$, not shown. The other four cells remain non-inferior.
\item S8, stopping minus fixed budget: $+.022$ to $+.036$ on the exact theories, every interval above 0, and $-.005$ to $+.025$ on the incomplete ones.
\end{itemize}
The preregistered analysis script referred to S2's splits by a wrong seed range (110--129 instead of 120--139). The S2 cells were re-run on S2's own splits. On the wrong range the differences were $-1.0$ and $-2.6$ points.

\paragraph{Decisions between studies.} S4 and S5 tested modifications suggested by earlier results. Each had a selection rule fixed on development splits, and an adoption rule fixed in its preregistration. Neither passed its adoption rule (Tables~\ref{tab:v4},~\ref{tab:v5}). The exception operator of S5 took two development iterations, both reported. The first allowed learned units as exception candidates, and it memorised training errors on splice. S8's stopping rule also took two development iterations. A plateau of the training loss stopped too late, because the loss keeps falling after the decisions are fixed. No variant of the second rule met the strict selection criterion, so the preregistered default was used. Stopping was adopted after S8, by the author's decision, as stated in that preregistration.
\begin{table}[t]\centering\small
\caption{Study S4: a revised candidate (skill-scaled learning rate and a gate that grows with $n$), 40 new splits. Top: Holm family (two-sided Wilcoxon). Bottom: non-inferiority, margin $-.02$ on the CI lower bound.}\label{tab:v4}
\resizebox{\textwidth}{!}{\begin{tabular}{llcccl}\toprule
id & comparison & $n$ & diff. & 95\% CI & verdict\\\midrule
H1 & splice: S4 cand.\ $-$ tuned bp & 20 & $+.089$ & $[.071,.111]$ & confirmed, 39/40 splits\\
H2 & splice: S4 cand.\ $-$ tuned bp & 100 & $+.032$ & $[.023,.040]$ & confirmed, 38/40\\
H3 & splice, leaf corruption .3: S4 cand.\ $-$ tuned bp & 20 & $+.157$ & $[.137,.178]$ & confirmed, 40/40\\
H4 & promoters: S4 cand.\ $-$ tuned KBANN-Adam & 10 & $+.119$ & $[.101,.140]$ & confirmed, 40/40\\
H5 & promoters: sample-size gate scaling $-$ full-strength gating & 10 & $+.046$ & $[.033,.059]$ & confirmed, 37/40\\
H6 & promoters: sample-size gate scaling $-$ full-strength gating & 20 & $+.029$ & $[.020,.039]$ & confirmed, 29/40\\\midrule
N1 & MONK-1 exact / incomplete: S4 cand.\ $-$ tuned bp & 20 & $+.002$ / $+.007$ & $[-.002,.006]$ / $[-.014,.028]$ & non-inferior\\
N1 & MONK-2 exact: S4 cand.\ $-$ tuned bp & 20 & $+.000$ & $[.000,.001]$ & non-inferior\\
N1 & MONK-2 incomplete: S4 cand.\ $-$ tuned bp & 20 & $-.048$ & $[-.065,-.030]$ & \textbf{not shown}\\
N1 & MONK-3 exact / incomplete: S4 cand.\ $-$ tuned bp & 20 & $-.007$ / $-.008$ & $[-.013,-.002]$ / $[-.015,-.002]$ & non-inferior\\
N2 & splice: S4 cand.\ $-$ original & 20 & $-.003$ & $[-.006,-.001]$ & non-inferior\\
N2 & tic-tac-toe incomplete: S4 cand.\ $-$ original & 300 & $-.012$ & $[-.016,-.009]$ & non-inferior\\\bottomrule
\end{tabular}}\end{table}
\begin{table}[t]\centering\small
\caption{Study S5: candidate F (the S4 candidate plus exception induction), 40 new splits. Top: Holm family. Bottom: non-inferiority (margin $-.02$). Credit, Moral and Loan are held out.}\label{tab:v5}
\resizebox{\textwidth}{!}{\begin{tabular}{llcccl}\toprule
id & comparison & $n$ & diff. & 95\% CI & verdict\\\midrule
K1, K2 & credit: F $-$ S4 cand. & 20 / 40 & $+.003$ / $+.001$ & $[-.001,.007]$ / $[-.003,.004]$ & \textbf{not confirmed} (32/40 ties)\\
K3 & MONK-2 incomplete: F $-$ S4 cand. & 20 & $+.136$ & $[.114,.158]$ & confirmed, 36/40\\
K4 & MONK-2 incomplete: F $-$ tuned bp & 20 & $+.110$ & $[.083,.136]$ & confirmed, 36/40\\
K5 & splice: F $-$ tuned bp & 20 & $+.099$ & $[.083,.116]$ & confirmed, 40/40\\
K6 & splice, leaf corruption .3: F $-$ tuned bp & 20 & $+.140$ & $[.123,.158]$ & confirmed, 40/40\\
K7 & promoters: F $-$ tuned KBANN-Adam & 10 & $+.110$ & $[.095,.127]$ & confirmed, 40/40\\\midrule
N1 & credit / moral: F $-$ tuned bp & 20, 40 / 20, 50 & $-.006$ to $+.000$ & lower bounds $\ge-.018$ & non-inferior\\
N1 & Student Loan: F $-$ tuned bp & 20 / 50 & $-.046$ / $-.010$ & $[-.059,-.036]$ / $[-.015,-.006]$ & \textbf{not shown} / non-inferior\\
N1 & MONK-1, MONK-2 (both theories): F $-$ tuned bp & 20 & $+.000$ to $+.110$ & lower bounds $\ge-.009$ & non-inferior\\
N1 & MONK-3 exact / incomplete: F $-$ tuned bp & 20 & $-.017$ / $-.031$ & $[-.033,-.004]$ / $[-.053,-.014]$ & \textbf{not shown}\\
N2 & no harm: F $-$ S4 cand. (5 conditions) & -- & $-.001$ to $+.000$ & lower bounds $\ge-.003$ & non-inferior\\\bottomrule
\end{tabular}}\end{table}
\begin{figure}[t]\centering
\begin{tikzpicture}
\begin{axis}[width=0.62\textwidth, height=8.8cm, xmin=-7, xmax=26, ymin=0.4, ymax=13.6,
  ytick={1,...,13}, yticklabels={{MONK-3 incompl., $n{=}20$ vs.\ tuned bp},{MONK-2 exact, $n{=}20$ vs.\ tuned bp},{ablation: induction (tic-tac-toe)},{ablation: learned certainty (prom.)},{ablation: rule targets (splice)},{promoters, $n{=}20$ vs.\ KBANN-Adam},{promoters, $n{=}10$ vs.\ KBANN-Adam},{splice, $n{=}20$ vs.\ tuned GBDT},{splice, wrong structure vs.\ tuned bp},{splice, leaf corr.\ .3 vs.\ tuned bp},{splice, $n{=}100$ vs.\ tuned bp},{splice, $n{=}20$ vs.\ tuned bp}, {splice, $n{=}20$ vs.\ tuned bp (S3)}}, yticklabel style={font=\scriptsize},
  xlabel={difference in test accuracy (points), 95\% CI}, xlabel style={font=\footnotesize},
  xtick={-5,0,5,10,15,20,25}, tick label style={font=\scriptsize}, axis lines=left,
  xmajorgrids, grid style={gray!15}, clip=false]
  \draw[gray!60] (axis cs:0,0.4) -- (axis cs:0,13.6);
  \addplot[only marks, mark=*, mark size=1.8pt, color=cblue,
    error bars/.cd, x dir=both, x explicit relative=false, x explicit, error bar style={line width=1pt}]
    coordinates {
    (8.2,13) +- (2.5,0) -= (2.3,0)
    (7.3,12) +- (1.8,0) -= (1.9,0)
    (4.9,11) +- (1.5,0) -= (1.3,0)
    (12.7,10) +- (3.2,0) -= (3.3,0)
    (7.0,9) +- (3.5,0) -= (3.3,0)
    (20.9,8) +- (3.6,0) -= (3.5,0)
    (7.9,7) +- (2.6,0) -= (2.6,0)
    (7.8,6) +- (1.8,0) -= (1.6,0)
    (11.4,5) +- (2.1,0) -= (2.1,0)
    (4.7,4) +- (1.4,0) -= (1.5,0)
    (1.0,3) +- (0.5,0) -= (0.6,0)
    };
  \addplot[only marks, mark=square*, mark size=1.8pt, color=corange,
    error bars/.cd, x dir=both, x explicit, error bar style={line width=1pt}]
    coordinates {
    (-1.4,2) +- (1.0,0) -= (1.2,0)
    (-3.3,1) +- (1.8,0) -= (2.1,0)
    };
  \node[font=\scriptsize, cblue, anchor=west] at (axis cs:14,9.5) {local method better};
  \node[font=\scriptsize, corange, anchor=west] at (axis cs:2,1.5) {limitation (tuned bp better)};
\end{axis}
\end{tikzpicture}
\caption{All preregistered superiority and limitation tests that were confirmed (studies S2 and S3, 20 new splits each, Holm-corrected within each study). Points are mean differences and bars are 95\% bootstrap CIs. Circles: the local method is better. Squares: the confirmed limitation, where tuned backpropagation is better with an exact or nearly exact theory and 20 examples, shown on MONK test sets disjoint from training (S11).}
\label{fig:forest}
\end{figure}
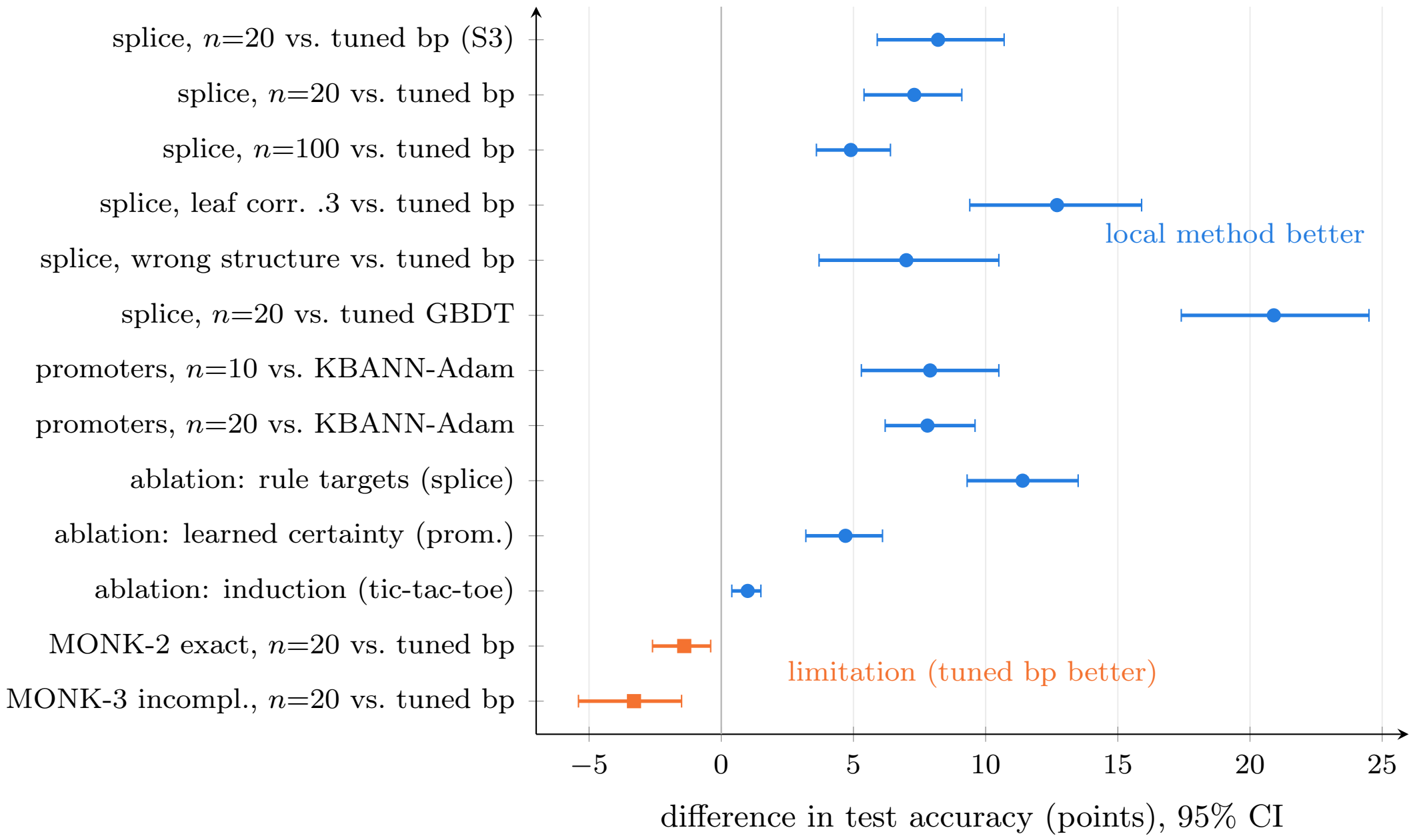

\section{Development phase (exploratory)}\label{app:dev}
The method was developed on 10 random splits of promoters, splice and tic-tac-toe, with the fixed training budget. These results guided the design, and they are not claims. The main results identify the relevant preregistered study, including the S11 re-analysis.
\begin{table}[t]\centering\small
\caption{Development pass (exploratory, 10 splits). Test accuracy (mean of 10 splits). \emph{Same network}: our network trained with backpropagation (bp), with compiled feedback only (``mean fb'', which has no per-example credit), or with the local method. $^\ast$: different from bp at $p<0.05$ (Wilcoxon).}\label{tab:main}
\begin{tabular}{lccccc}\toprule
\textbf{Splice} ($n$) & 20 & 50 & 100 & 500 & 2000\\\midrule
mean fb (same net) & .674$^\ast$ & .755$^\ast$ & .803$^\ast$ & .915$^\ast$ & .947\\
bp (same net) & .755 & .826 & .874 & .930 & .951\\
\textbf{local (ours)} & \textbf{.852}$^\ast$ & \textbf{.879}$^\ast$ & \textbf{.902}$^\ast$ & .934$^\ast$ & .947\\\midrule
GBDT (tuned) & .607 & .787 & .897 & .947 & .956\\
logistic regression (tuned) & .611 & .758 & .841 & .939 & .956\\
KBANN, Adam (tuned) & .603 & .728 & .803 & .920 & .950\\\midrule
\textbf{Promoters} ($n$) & 10 & 20 & 40 & 80 & \\\midrule
bp (same net) & .881 & .929 & .947 & .973 &\\
local (ours) & .870 & .929 & .959 & .985 &\\
local, targets only & \textbf{.897} & \textbf{.952}$^\ast$ & .965 & .962 &\\\midrule
KBANN, Adam (tuned) & .733 & .867 & .918 & .935 &\\
MLP, Adam (tuned) & .646 & .740 & .847 & .896 &\\
GBDT (tuned) & .630 & .706 & .805 & .888 &\\\bottomrule
\end{tabular}\end{table}

On splice, compiled mean feedback without per-example credit trails backpropagation by 7--8 points. Adding abductive targets reverses this, to $+9.7$, $+5.3$ and $+2.8$ points at $n=20,50,100$.
\begin{table}[t]\centering\small
\caption{Robustness. Splice, $n=20/100/500$. Tic-tac-toe, $n=50/100/300$. Untrained theory accuracy in brackets. Splice rows use the method without induction; on splice, induction changes accuracy by at most $\pm.003$.}\label{tab:robust}
\begin{tabular}{llccc}\toprule
domain, theory & method & & & \\\midrule
splice, leaf .3 [.531] & bp & .555 & .657 & .835\\
 & local & \textbf{.728}$^\ast$ & \textbf{.810}$^\ast$ & \textbf{.897}$^\ast$\\
splice, struct .3 [.577] & bp & .696 & .828 & .923\\
 & local & \textbf{.779}$^\ast$ & \textbf{.869}$^\ast$ & .929\\
splice, any & GBDT, no theory & .607 & .897 & .947\\\midrule
tic-tac-toe, incomplete [.827] & bp & .856 & .908 & .942\\
 & local, no induction & .841$^\ast$ & .889$^\ast$ & .934$^\ast$\\
 & local & .841 & .901 & .945\\
tic-tac-toe, struct .3 [.831] & bp & .891 & .955 & .985\\
 & local, no induction & .823$^\ast$ & .879$^\ast$ & .909$^\ast$\\
 & local & .846$^\ast$ & .907$^\ast$ & .948\\\bottomrule
\end{tabular}\end{table}

\begin{table}[t]\centering\small
\caption{Ablation (change in accuracy when one component is removed; correct theory). $^\ast$: $p<0.05$ against the full method.}\label{tab:abl}
\begin{tabular}{lcccc|ccc}\toprule
& \multicolumn{4}{c|}{promoters $n=10/20/40/80$} & \multicolumn{3}{c}{splice $n=20/100/500$}\\\midrule
rule targets & $-.010$ & $-.008$ & $-.017$ & $-.023$ & $\mathbf{-.128}^\ast$ & $\mathbf{-.068}^\ast$ & $-.009^\ast$\\
gating & $+.026$ & $+.024^\ast$ & $+.012$ & $-.023$ & $-.012^\ast$ & $-.008^\ast$ & $-.005$\\
metaplasticity & $+.005$ & $-.001$ & $+.003$ & $-.008$ & $-.055^\ast$ & $-.020^\ast$ & $-.008^\ast$\\
structural plasticity & $+.005$ & $+.008$ & $+.009$ & $.000$ & $.000$ & $-.004$ & $-.008^\ast$\\
learned certainty & $\mathbf{-.083}^\ast$ & $-.048^\ast$ & $-.036^\ast$ & $-.035^\ast$ & $\mathbf{-.120}^\ast$ & $-.033^\ast$ & $-.007^\ast$\\
skill-based trust & $-.014$ & $-.008$ & $+.005$ & $-.008$ & $-.044^\ast$ & $-.022^\ast$ & $-.002$\\
free units & $-.009$ & $-.015$ & $-.012$ & $-.035$ & $-.023$ & $-.006$ & $-.004$\\
phase neurons & $\mathbf{-.111}^\ast$ & $-.100^\ast$ & $-.091^\ast$ & $-.096^\ast$ & \multicolumn{3}{c}{(all magnitude)}\\\bottomrule
\end{tabular}\end{table}

\paragraph{Leave-one-out on promoters.} Over 10 seeds, the direct-feedback local deep network makes $1.9\pm0.5$ leave-one-out errors, backpropagation on the same network $2.0\pm0.9$, and tuned KBANN with Adam $5.9\pm0.7$; the original KBANN reported 4~\citep{towell1990promoters}, with each held-out example's output averaged over ten runs before classification, whereas our figures are mean errors per seed. For the local rule used in the main studies, the figure is $2.7\pm0.8$ errors. McNemar tests using per-example majority decisions across seeds found no significant difference between that rule and the direct, backpropagation or tuned KBANN variants.

\paragraph{Exceptions on splice.} After removing the theory's ``not stop'' exception, enabling the earlier exception criterion cost $2.1$ points at $n=100$ compared with OR-only induction. The exception carries little information in this data, so a fair test needed another domain (S5).

\section{Pilot: Conway's Life rule}\label{app:life}
On the 512-neighbourhood Life cell rule (10 seeds, unseen neighbourhoods as test), the compiled rule fits in a single phase unit, $c=n_{\mathrm{live}}+\tfrac12\mathbf{1}\{\text{centre alive}\}$, with phase $2\pi(c-3)/10$. The exploratory complex model matched or exceeded the KBANN baseline (8 neurons, 80 synapses, backpropagation) at every evaluated size for full and wrong rules. With wrong rules and 16 examples it achieved .915 against .851. At $n=128$ with partial rules, the complex model scored .988 and KBANN scored .988 to three decimals, and .993 versus 1.000 at $n=256$. The complex model used one live neuron and 10 synapses on average at the largest size for full and wrong rules, and two live neurons and 15 synapses on average for partial rules.\end{document}